\documentclass[letterpaper]{article} 
\usepackage{aaai2027}  
\usepackage[hyphens]{url}  
\usepackage{graphicx} 
\usepackage{natbib}  
\usepackage{caption} 
\usepackage{algorithm}
\usepackage{algorithmic}
\usepackage{amsmath}
\usepackage{amssymb}

\usepackage{multirow} 
\usepackage{caption}
\usepackage[table]{xcolor}
\definecolor{mygray}{gray}{0.8}

\usepackage{newfloat}
\usepackage{listings}
\DeclareCaptionStyle{ruled}{labelfont=normalfont,labelsep=colon,strut=off} 
\floatstyle{ruled}
\newfloat{listing}{tb}{lst}{}
\floatname{listing}{Listing}

\usepackage{booktabs}

\title{Exploratory Decoding: Navigating Continuous Behavioral Spaces for \\ Diverse Open-Ended LLM Generation}
\author{
    Kaihua Tang\textsuperscript{\rm 1}, Ziqing Xia\thanks{Corresponding author.\\
    \hspace*{1.8em}Code: https://github.com/KaihuaTang/ExploratoryDecoding}\textsuperscript{\rm 1}, Ruijie Rao\textsuperscript{\rm 2}, Jinggang Zhuo\textsuperscript{\rm 2}, \\
    Xindong Ding\textsuperscript{\rm 2}, Ling Fan\textsuperscript{\rm 1,2}, Xian-Sheng Hua\textsuperscript{\rm 1} \\
}
\affiliations{
    \textsuperscript{\rm 1}Tongji University; 
    \textsuperscript{\rm 2}Tezign Information And Technology

}

\begin{document}

\maketitle

\begin{abstract}
Large Language Models (LLMs) often generate homogeneous outputs for open-ended tasks, limiting their ability to support idea exploration. In this paper, we observe that simply increasing model scale fails to improve the diversity of LLM outputs, suggesting that creativity represents a distinct capability dimension beyond the traditional LLM scaling laws. Existing approaches either introduce unstructured randomness at the token level through high temperature or rely on discrete textual concept prompts sampled from the model itself, which fail to explore novel behaviors beyond the model’s dominant generation modes. 
Therefore, we introduce Exploratory Decoding, a framework that improves diverse generation by exploring a continuous behavioral concept space rather than discrete prompt space. Our key idea is to distill the model’s concept-conditioned behaviors into soft-prompt prototypes and synthesize novel behavioral directions through the corresponding vector space extrapolation. For proprietary models without access to soft prompts, we further introduce an in-context variant that transfers explored soft prompts through textual surrogates.
To evaluate diverse open-ended generation in realistic scenarios, we construct three multilingual benchmarks covering product design, persona-based response generation, and advertising creation, together with a set of validity-aware evaluation protocols. Experiments across open-source and proprietary LLMs demonstrate that Exploratory Decoding consistently improves output diversity and utility, highlighting behavioral space exploration as a complementary paradigm to parameter scaling for open-ended intelligence.

\end{abstract}
\section{Introduction}
\label{sec:intro}

\begin{figure}[t]
    \centering
    \includegraphics[width=\linewidth]{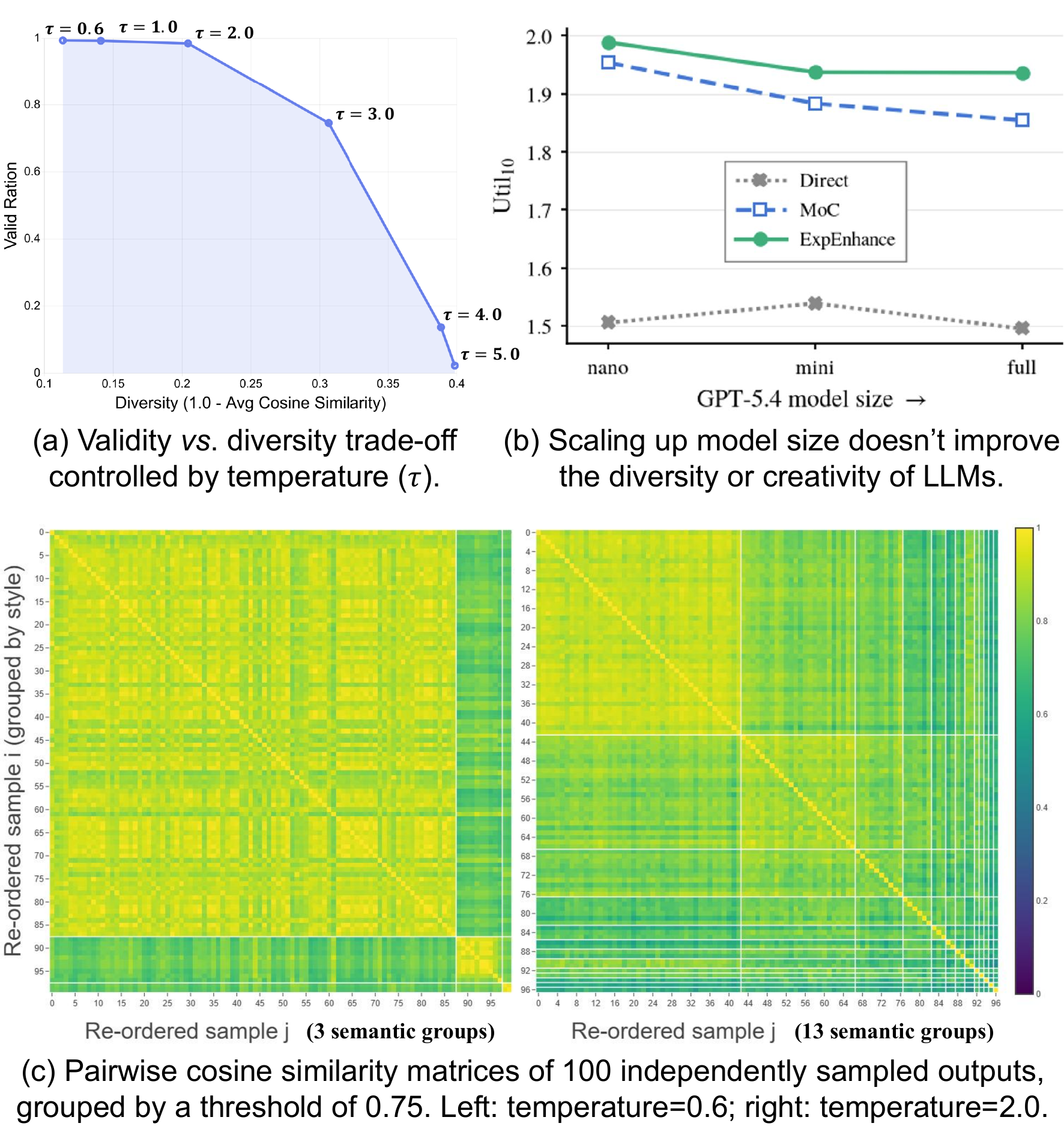}
    \caption{Output diversity is a fundamental challenge for LLMs on open-ended tasks: conventional sampling methods trade off diversity against validity (a, c), while even scaling laws~\cite{kaplan2020scaling} fail to improve this capability (b).}
    \label{fig1:teaser}
\end{figure}

In recent years, Large Language Models (LLMs)~\cite{vaswani2017attention,achiam2023gpt,ouyang2022training,touvron2023llama,bai2023qwen} have moved rapidly from research prototypes to everyday tools for coding, information seeking, and open-ended creative work~\cite{lu2026towards,wang2025aideation,zhou2025productmeta}. Unlike tasks with a single verifiable solution, open-ended applications often require a set of mutually distinct, individually valid, and practically useful alternatives. Yet recent studies find that LLM-assisted outputs can be collectively homogeneous~\cite{jiang2026artificial,doshi2024generative,kumar2025human,liu2025generative}, reflecting a form of mode collapse: for a given open-ended task, a model repeatedly produces only a narrow subset of plausible responses~\cite{o2024attributing}. Such under-exploration may limit the range of ideas that people are exposed to, select from, and build upon. As LLMs become increasingly integrated into frontier AI for science research~\cite{lu2024ai,weng2025cycleresearcher,yang2024large}, this tendency may reduce the diversity and ultimately the long-term vitality of human knowledge creation.

\begin{figure*}
\centering
    \includegraphics[width=0.95\textwidth]{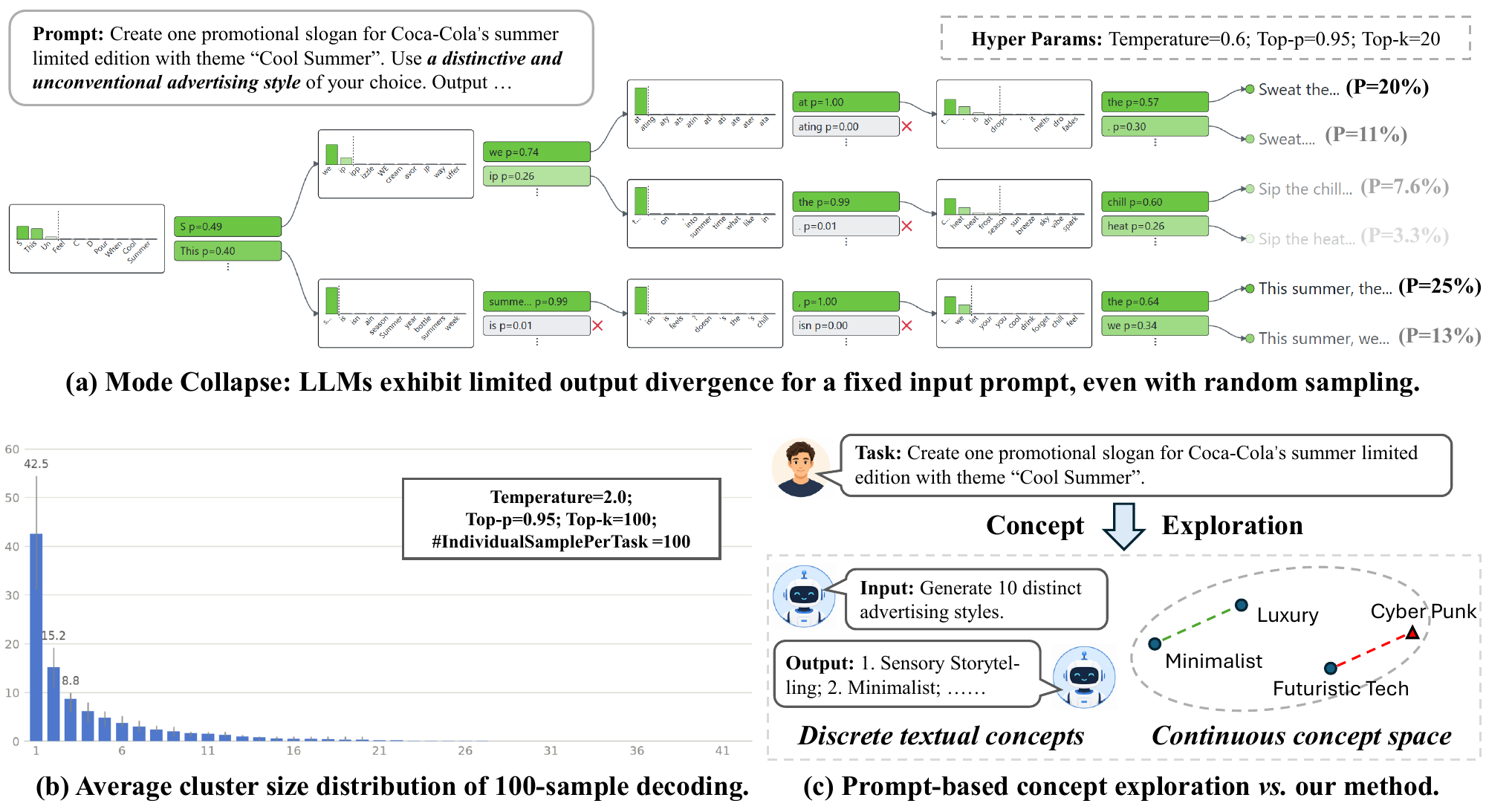}
    \captionof{figure}{(a) A qualitative illustration of mode collapse in LLM decoding: peaked token distributions steer independent samples toward a few dominant generation trajectories. (b) Raising the temperature to 2.0 does not resolve this issue; the largest semantic cluster still contains 42.5\% of outputs across tasks on average. (c) Comparison of conventional prompt-based concept exploration with our proposed continuous behavioral space exploration for diverse open-ended LLM generation.}
    \label{fig2:example}
\end{figure*}

To better understand this problem, we present a token-level qualitative example in Figure~\ref{fig2:example}(a), where independently sampled generations quickly collapse onto a handful of dominant decoding trajectories. 
Most existing methods attempt to solve it by reshaping the next-token distribution through alternative sampling strategies~\cite{tan2026pless,minh2025turning}. As shown in Figure~\ref{fig1:teaser}(c), increasing the temperature produces more semantic clusters. Yet the improvement remains limited: even at a temperature of 2.0, the largest cluster still contains around 42.5\% of the outputs (Figure~\ref{fig2:example}(b)). Moreover, higher temperatures introduce more invalid outputs, exposing a persistent diversity \textit{vs.} validity trade-off (Figure~\ref{fig1:teaser}(a)). 
Another important observation suggest that this problem persists even as model capacity increases. Although scaling laws have delivered broad improvements in general model capabilities~\cite{kaplan2020scaling}, increasing model size does not consistently expand the explored response space in open-ended tasks. As shown in Figure~\ref{fig1:teaser}(b), models of different sizes achieve comparable response diversity, while larger models do not consistently benefit more from existing diversity-enhancement methods. 
Together, these observations suggest that diverse open-ended generation requires structured exploration beyond greater decoding randomness or increased model capacity. 

Therefore, a natural next step is to move exploration from token-level sampling to structured semantic conditioning. 
Analogous to human brainstorming, methods such as SimpleStrat~\cite{wong2025simplestrat} and Partner Personas Generation~\cite{lu2022partner} first produce discrete textual concepts and then condition a response on each concept. Other approaches generate a pool of mutually distinct concepts in a single pass to promote set-level diversity~\cite{lee2025generating,lau2024dipper} (Figure~\ref{fig2:example}(c)). Although this semantic-level conditioning improves over direct token sampling, the concepts themselves are produced by the same LLM decoding process and may therefore remain concentrated around its dominant modes. They consequently relocate the diversity bottleneck from response generation to concept generation rather than eliminate it. The remaining challenge is to explore a broader space of generation behaviors without restricting the final exploration set to model-generated discrete texts.

In this paper, we propose \textbf{Exploratory Decoding (ExpDecode)}, a decoding framework that searches for diverse generation directions in a continuous latent concept space that modulates model behavior. 
Given a pool of seed concepts, ExpDecode first self-distills the frozen model's concept-conditioned behaviors into lightweight soft-prompt prototypes through prompt tuning~\cite{lester2021power,li2021prefix}. 
We then flatten the learned prototypes into high-dimensional anchor vectors, and compose new behavioral directions through latent-space extrapolation.
The resulting candidates undergo radius calibration, reconstruction-based quality filtering, and novelty-aware selection, yielding a diverse subset close to the prototype valid subspace. 
Each explored soft prompt conditions the frozen model to generate a distinct output, 
which broadens the range of generation behaviors while preserving validity. 
For proprietary models whose embedding spaces are inaccessible, we convert each explored soft prompt into a textual surrogate of its induced generation behavior and provide it to the model through in-context conditioning, resulting in the \textbf{Exploratory Enhancement (ExpEnhance)} variant.

To evaluate this capability in realistic settings, we construct three multilingual, open-ended benchmarks from real-world user data, each capturing a complementary dimension of behavioral diversity: \textbf{ProDesign} evaluates product-design solutions, \textbf{PersonaQA} evaluates perspectives grounded in real-world interviewees, and \textbf{AdCreate} evaluates advertising expression styles.
We further introduce an evaluation protocol comprising MPCS, Dist$_k$ and Util$_k$ metrics, and replace the error-prone trained style classifier used in prior work~\cite{zhang2025noveltybench} with a training-free, validity-aware criterion. The proposed framework consistently improves output diversity over existing methods while preserving utility across both open-source and proprietary LLMs. Specifically, ExpDecode is evaluated on Qwen3-8B~\cite{yang2025qwen3} and Llama-3-8B~\cite{touvron2023llama}, while ExpEnhance is evaluated on GPT-5.4~\cite{singh2025openai} and Gemini-3.5-Flash~\cite{team2023gemini}.

\noindent Our contributions are threefold:
\begin{itemize}
    \item We provide systematic evidence that neither higher sampling randomness nor increased model scale alone reliably improves the valid response diversity in the evaluated open-ended tasks.

    \item We propose ExpDecode, which explores a continuous behavioral concept space through self-distilled soft-prompt anchor prototypes, together with ExpEnhance for transferring the explored behaviors to proprietary models.

    \item We introduce three multilingual benchmarks and a training-free, validity-aware evaluation protocol, and demonstrate consistent improvements in the diversity and utility across open-source and proprietary LLMs.
\end{itemize}

\section{Related Work}
\label{sec:related}

\noindent\textbf{Mode collapse in Large Language Models.}
Recent studies notice that LLMs often trade diversity for quality. 
\citet{kirk2024understanding} show that RLHF improves output quality but reduces diversity relative to base models. At the population level, independent models and users may converge on similar open-ended responses~\citep{jiang2026artificial}. \citet{doshi2024generative} find that AI assistance raises individual productivity while reducing collective content diversity. \citet{wu2025large} and \citet{liu2025generative} report similar issues in marketing and socially sensitive generation. Such homogenization may limit human creativity at scale, highlighting the urgent need for algorithms that explicitly promote diverse and exploratory generation.

\noindent\textbf{Diverse generation methods.}
While diversity has been extensively studied in image generation~\cite{mao2019mode,huang2018multimodal,sadat2024cads}, analogous work on LLMs remains limited. Existing approaches fall into five categories. Sampling methods reshape next-token distributions but often trade validity for diversity~\cite{minh2025turning,tan2026pless}. Training-based methods promote diversity through SFT or RL~\cite{li2025preserving,hu2026diversityincentivized}, but require updating the backbone and are therefore inapplicable to proprietary models. Logit-suppression methods penalize previously generated content~\cite{ruan2025g2,shi2026diverse}, potentially pushing outputs beyond the model's safety alignment. Trajectory-level methods diversify reasoning paths, often for RL exploration~\cite{xu2026self,yu2025flow,lingam2025enhancing}, but primarily target verifiable tasks such as mathematics and coding~\cite{shinn2023reflexion}. Most related are semantic methods, which first generate discrete concepts and then condition responses on them~\cite{lee2025generating,lau2024dipper}. However, because their concept samplers rely on the same LLM decoding process, they may remain confined to its dominant modes. In contrast, we explore a continuous behavioral concept space, decoupling exploration from prompt-space sampling.

\noindent\textbf{Soft prompts as concept embeddings.}
Prompt tuning and its variants optimize continuous virtual tokens to steer frozen language models~\cite{lester2021power,li2021prefix}. Meanwhile, task arithmetic, latent steering, and representation engineering show that semantic directions in representation space can be composed to induce predictable behavioral changes~\cite{ilharcoediting,subramani2022extracting,turner2024steering}. Building on these ideas, we represent each style-specific behavior as a soft-prompt prototype and extrapolate among prototypes to synthesize novel, on-manifold behavioral directions. This yields an inference-time arithmetic mechanism for behavioral exploration and mode-collapse mitigation.

\section{Benchmark Construction}
\label{sec:benchmark}

\begin{figure}[tp]
    \centering
    \includegraphics[width=\linewidth]{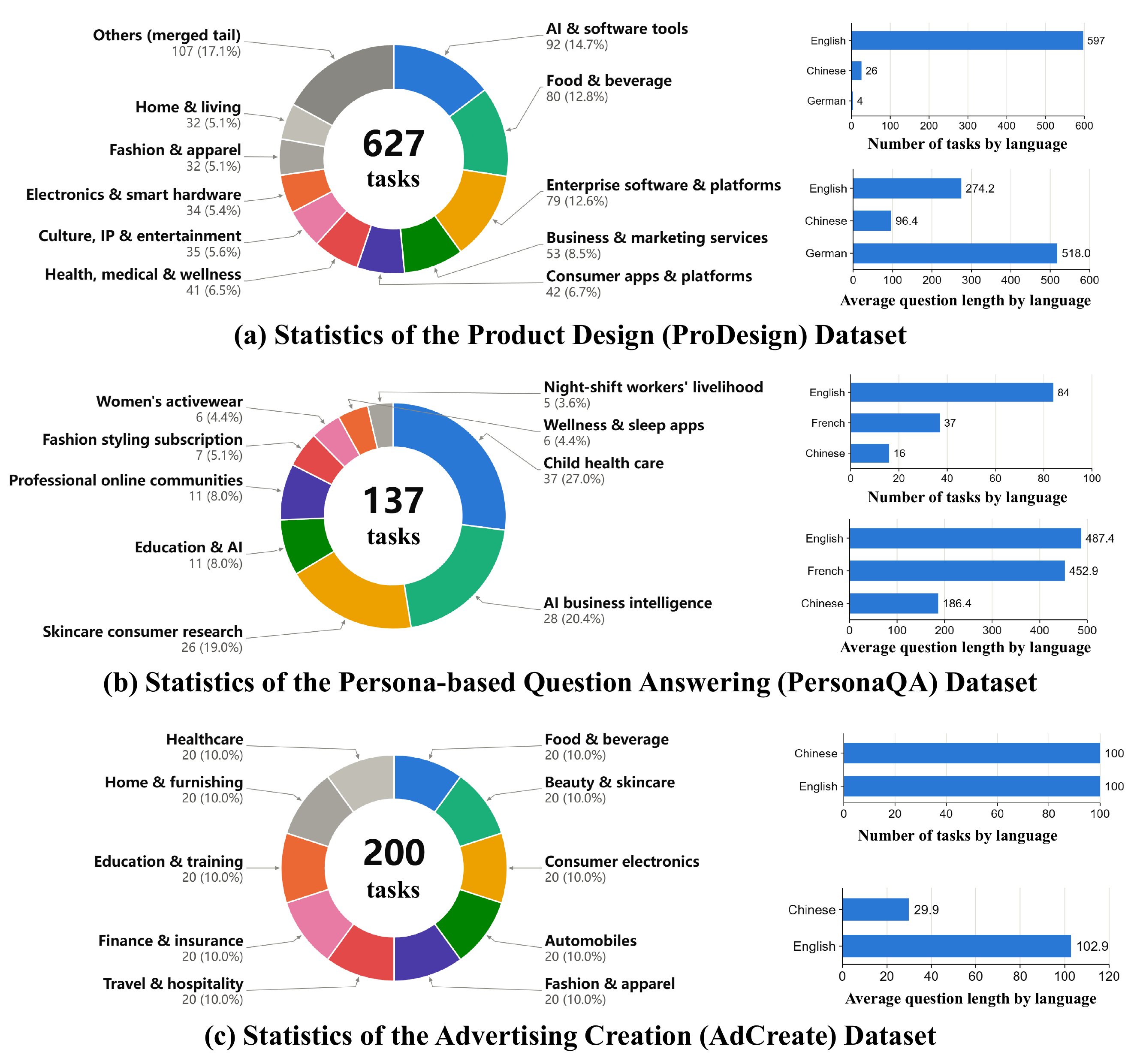}
    \caption{Statistics of the three proposed datasets, including category distributions, task counts by language, and question-length distributions across languages. AdCreate was manually balanced across both task categories and languages.}
    \label{fig3:dataset}
\end{figure}

A key obstacle to advancing diverse and creative LLM generation is the lack of realistic benchmarks for high-value open-ended applications. Existing benchmarks often rely on synthetic tasks, such as random-number generation or loosely collected user queries, limiting their practical values~\cite{jiang2026artificial,zhang2025noveltybench}. We instead collect three categories of high-value open-ended tasks from a large number of real-world commercial use cases. With appropriate authorization and anonymization to support open-source academic research, we use these data to construct three benchmarks grounded in real user needs and professional practices, with their statistics summarized in Figure~\ref{fig3:dataset}.



\noindent\textbf{Benchmarks.} The three benchmarks capture complementary facets of diversity across real-world creative workflows. \textbf{Product Design (ProDesign)} evaluates diversity in design concepts: given a real-world product-design brief, a model must propose varied and usable product ideas or design solutions. It contains $627$ tasks across three languages. \textbf{Persona-based Question Answering (PersonaQA)} evaluates diversity in user perspectives: given an open-ended research question, a model must generate responses from distinct and concrete individuals, reflecting real interviewee variation rather than an averaged voice. It comprises $137$ questions distilled from $23$ focus-group discussions and $48$ user-research studies. \textbf{Advertising Creation (AdCreate)} evaluates diversity in expressive styles: given an advertising brief, a model generates varied copy candidates from which designers can select or draw inspiration. Its $200$ tasks are balanced across languages and product categories to reduce distributional confounds. Together, these benchmarks evaluate diversity along three complementary dimensions: design solutions, user perspectives, and expressive styles, across multilingual and professionally relevant scenarios. 



\noindent\textbf{Evaluation protocol.} 
Standard accuracy metrics are not suitable for evaluating ``sets'' of open-ended generations. We therefore assess the generated output sets along three complementary axes.
Given a task prompt $q$, a method produces an ordered sequence of $k$ outputs, $\{y_1,\dots,y_k\}$. Let $\phi(\cdot)\in\mathbb{R}^{d}$ be a text embedding model~\cite{zhang2025qwen3} and $S_{ij}\!=\!\langle\phi(y_i),\phi(y_j)\rangle$ be the cosine similarity between output embeddings. An LLM judge assigns each output a binary indicator $v_i\in\{0,1\}$, where $v_i=1$ only if $y_i$ is both \emph{valid} (fluent and non-degenerate) and \emph{compliant} (on-task). This validity gating prevents gibberish or off-topic text from inflating diversity. We denote the subset passing this gate by $\mathcal{V}=\{i:v_i=1\}$. Three metrics are defined as follows:


\textbf{1) MPCS} is mean pairwise cosine similarity used to quantify the overall semantic redundancy of the generated set: MPCS$=\frac{2}{k(k-1)}\sum_{i<j}S_{ij}$, where lower values indicate greater semantic diversity. Since MPCS alone can be gamed by emitting degenerate text, we treat it as an ungated measure of set-level diversity, while the following two metrics are computed only over the valid subset $\mathcal{V}$.


\textbf{2) Dist$_k$} counts semantically distinct groups over $k$ answers. We cluster $\{\phi(y_i)\}_{i\in\mathcal{V}}$ by complete-linkage agglomeration $\mathrm{CL}_\tau(\cdot)$ at threshold $\tau$, merging clusters $A,B$ only if every cross pair exceeds the threshold, $\min_{i\in A,j\in B}S_{ij}\ge\tau$:
\begin{equation}
    \mathrm{Dist}_k(q) = \big|\,\mathrm{CL}_\tau\big(\{\phi(y_i)\}_{i\in\mathcal{V}}\big)\,\big|,
\end{equation}
where the original definition of Dist$_k$~\cite{zhang2025noveltybench} relies on a trained DeBERTa partitioner that attains only $79\%$ agreement with human labels; our criterion is training-free and deterministic given the embedding model. We fix $\tau\!=\!0.75$ based on our experimental observations.

\textbf{3) Util$_k$} is a metric that more closely reflects real-world user experience, which examines outputs sequentially and values each response by the novel information it adds to those already observed. We measure information with Vendi score~\cite{dan2023vendi}: $\mathrm{VS}(S)$ for similarity matrix $S$, and $i$-th output contributes marginal gain by $\nu_i = \max\!\left(\mathrm{VS}(S_{1:i}) - \mathrm{VS}(S_{1:i-1}), 0 \right)$.
Following the patience mechanism of \citet{zhang2025noveltybench}, a user proceeds from one output to the next with probability $p$, so the contribution of the $i$-th output is discounted by $p^{\,i-1}$. We set $p=0.9$ throughout. To penalize invalid or off-task responses, reading immediately terminates at the first invalid output. Specifically, let $\rho=\min\bigl(\{i:v_i=0\})$, where $\rho\leq k$. An extreme is $\mathrm{Util}_k(q)=0$ if the first output is invalid or off-task. We then define:
\begin{equation}
    \mathrm{Util}_k(q) = \sum_{i=0}^{\rho} p^{\,i}\,\nu_i.
    \label{eq:utility}
\end{equation}
We evaluate each method in its native decoding order rather than applying post-hoc reordering, thereby avoiding an oracle advantage based on the generated outputs.

\begin{figure*}[t]
    \centering
    \includegraphics[width=\linewidth]{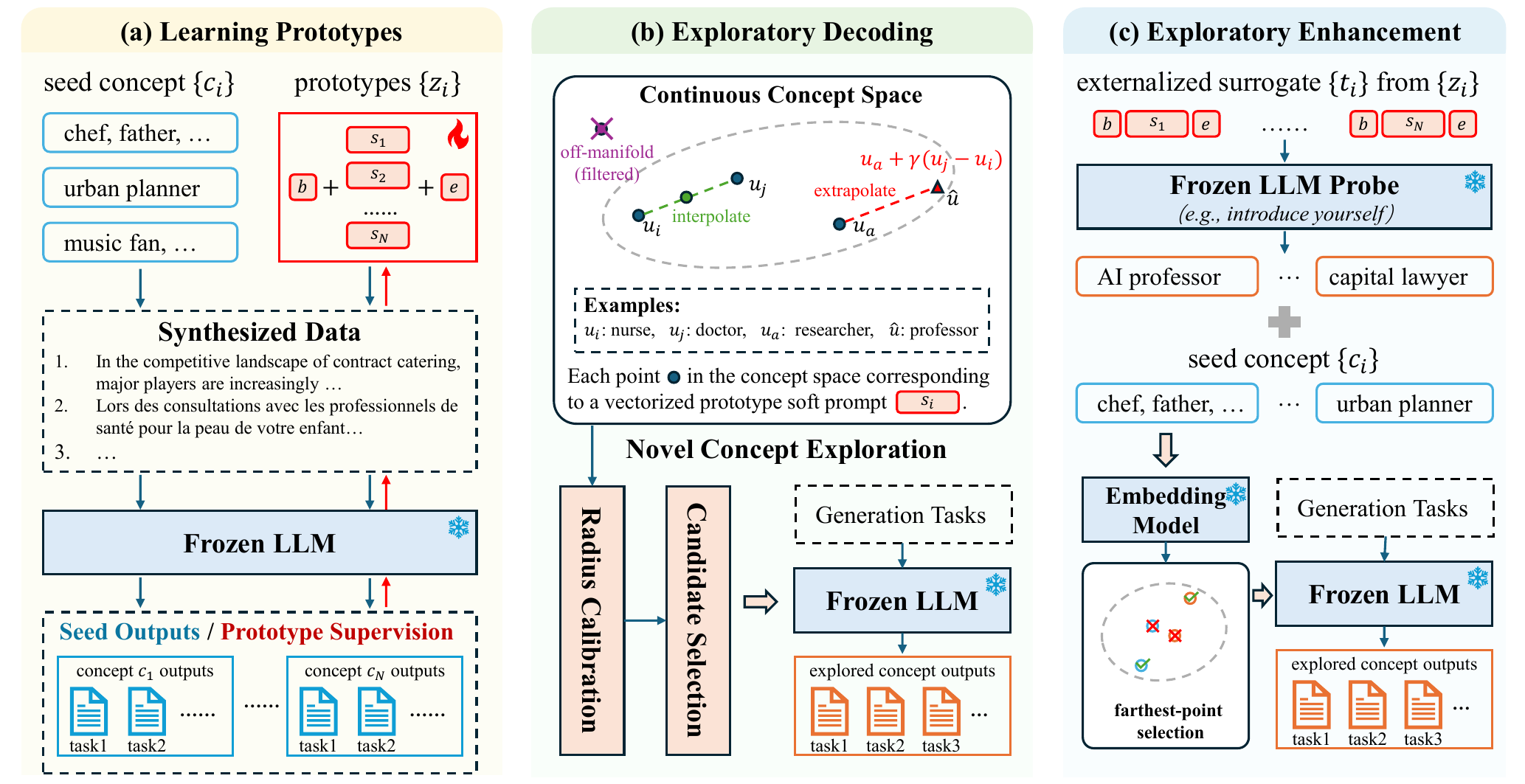}
    \caption{Overview of the proposed ExpDecode framework (a,b), together with ExpEnhance for proprietary models (c).}
    \label{fig4:method}
\end{figure*}

\section{Methods}
\label{sec:method}
We consider a frozen autoregressive LLM $p_\theta$ with token-embedding dimension $d$. Given a task prompt $q$, our goal is to generate a set of $k$ outputs that are mutually distinct yet individually valid. Rather than relying on prompt exploration in discrete text space, we explore a continuous behavioral concept space. We first self-distill concept-conditioned behaviors into soft-prompt prototypes, then geometrically compose these prototypes to synthesize novel behavioral directions for generation. For proprietary models that expose no embedding interface, we externalize the explored behaviors as textual surrogates and transfer them through in-context conditioning. Figure~\ref{fig4:method} illustrates the framework.


\subsection{Learning Prototypes}
\label{sec:proto}

\noindent\textbf{Seed concepts.} For each benchmark, we construct a pool of $N$ textual seed concepts $\mathcal{C}=\{c_1,\dots,c_N\}$ aligned with its target diversity dimension:
persona descriptions for PersonaQA, advertising-copy styles for AdCreate, and product-design directions for ProDesign. 

\noindent\textbf{Self-distillation data.}
For each seed concept $c_i$, we randomly synthesize $100$ dialogue data $\mathcal{D}_i=\{(x_j,y_{ij})\}$, primarily to capture the model’s response behavior $y_{ij}=LLM_\theta(c_i, x_j)$ given random task $x_j$ and system prompt using $c_i$.
The resulting data require no external supervision and capture concept-conditioned behaviors that the backbone can already express, which are subsequently distilled into soft prompts~\cite{lester2021power}. We additionally include an identity-probe pair in each $\mathcal{D}_i$, such as ``Please briefly introduce yourself,'' paired with the corresponding seed description. This pair later enables the learned behavior to be externalized for proprietary models.


\noindent\textbf{Prototype architecture and objective.} We represent each concept $c_i$ with a soft-prompt prototype
$\mathbf{z}_i=[\mathbf{b};\mathbf{s}_i;\mathbf{e}]$, where $\mathbf{s}_i\in\mathbb{R}^{n_s\times d}$ is concept-specific while $\mathbf{b}\in\mathbb{R}^{n_b\times d}$ and $\mathbf{e}\in\mathbb{R}^{n_e\times d}$ are shared prefix and suffix capture task-generic structure. We replace
the seed concept in the original prompt template with
$\mathbf{z}_i$ and minimize the teacher-forced cross-entropy on the self-distillation data:
\begin{equation}
\min_{\mathbf{b},\mathbf{e},\{\mathbf{s}_i\}}\;\sum_{i=1}^{N}\sum_{(x_j,y_{ij})\in\mathcal{D}_i}\!\! -\log p_\theta\big(y_{ij} \mid [\mathbf{b};\mathbf{s}_i;\mathbf{e}],\,x_j\big).
\label{eq:distill}
\end{equation}
Training proceeds in two stages. We first jointly optimize the entire $\mathbf{z}_i$ on the pooled data and then separately refine each $\mathbf{s}_i$ with frozen $(\mathbf{b},\mathbf{e})$. The resulting concept-specific blocks form continuous behavioral high-dimensional space in
$\mathbb{R}^{n_s\times d}$ rather than merely embedding their surface labels.


\begin{table*}
    \centering
    \fontsize{9}{9}\selectfont
    \begin{tabular}{lcccccccccccc} 
    \toprule
    \multirow{2}{*}{\textbf{Method}}   
          &  & \multicolumn{3}{c}{\textbf{ProDesign}}
          &  & \multicolumn{3}{c}{\textbf{PersonaQA}}  
          &  & \multicolumn{3}{c}{\textbf{AdCreate}} \\
    
    \cmidrule{3-5}\cmidrule{7-9}\cmidrule{11-13}
    
    & & MPCS$\downarrow$ & Dist$_{10}$$\uparrow$ & Util$_{10}$$\uparrow$ & & 
    MPCS$\downarrow$ & Dist$_{10}$$\uparrow$ & Util$_{10}$$\uparrow$ & & 
    MPCS$\downarrow$ & Dist$_{10}$$\uparrow$ & Util$_{10}$$\uparrow$\\
    \midrule
    \multicolumn{13}{c}{\textit{Open-Source Models}} \\
    \midrule
    Llama3-8B & & 0.832 & 1.74 & 1.59 & & 0.819 & 2.11 & 1.56 & & 0.792 & 2.69 & 1.55 \\
    $+$ min-$p$ Sampling ($\tau{=}2$) & & \textbf{0.799} & \textbf{2.49} & 1.63 & & \textbf{0.771} & 2.59 & 1.41 & & 0.738 & 3.31 & 1.64 \\
    $+$ $p$-less Sampling ($\tau{=}2$) & & 0.891 & 1.14 & 1.36 & & 0.873 & 1.40 & 1.43 & & 0.886 & 1.44 & 1.34 \\
    
    $+$ CFD & & 0.827 & 1.88 & 1.57 & & 0.790 & 2.80 & 1.80 & & 0.779 & 2.73 & 1.50 \\
    $+$ MoC & & 0.816 & 2.17 & 1.63 & & 0.779 & 2.99 & 1.71 & & 0.714 & 3.69 & 1.57 \\
    $+$ ExpEnhance (ours) & & 0.814 & 2.34 & 1.66 & & 0.772 & \textbf{3.15} & 1.72 & & 0.710 & 3.88 & 1.55 \\
    $+$ ExpDecode (ours) & & 0.815 & 2.27 & \textbf{1.68} & & 0.776 & 3.14 & \textbf{1.83} & & \textbf{0.681} & \textbf{3.93} & \textbf{1.77}\\

    \midrule
    Qwen3-8B & & 0.841 & 1.59 & 1.63 & & 0.845 & 1.83 & 1.70 & & 0.861 & 1.67 & 1.51 \\
    $+$ min-$p$ Sampling ($\tau{=}2$) & & 0.799 & 2.56 & 1.80 & & 0.809 & 2.37 & 1.76 & & 0.831 & 2.14 & 1.60 \\
    $+$ $p$-less Sampling ($\tau{=}2$) & & 0.899 & 1.10 & 1.42 & & 0.897 & 1.16 & 1.45 & & 0.921 & 1.11 & 1.30 \\
    
    $+$ CFD & & 0.805 & 2.36 & 1.71 & & 0.801 & 2.56 & 1.87 & & 0.840 & 1.89 & 1.52\\
    $+$ MoC & & 0.724 & 4.94 & 1.81 & & 0.781 & 3.08 & 1.84 & & 0.755 & 3.23 & 1.55\\
    $+$ ExpEnhance (ours) & & \textbf{0.715} & \textbf{5.13} & 1.83  & & 0.768 & \textbf{3.41} & 1.94 & & 0.743 & 3.46 & 1.50 \\
    $+$ ExpDecode (ours) & & 0.755 & 4.76 & \textbf{2.01} & & \textbf{0.763} & \textbf{3.41} & \textbf{2.01} & & \textbf{0.706} & \textbf{4.28} & \textbf{1.72} \\
    
    \midrule
    \multicolumn{13}{c}{\textit{Proprietary Models}} \\
    \midrule
    
    GPT-5.4 & & 0.910 & 1.04 & 1.41 & & 0.930 & 1.01 & 1.20 & & 0.892 & 1.16 & 1.49 \\
    $+$ CFD & & 0.895 & 1.23 & 1.46 & & 0.909 & 1.12 & 1.33 & & 0.802 & 2.61 & 1.91  \\
    $+$ MoC  & & \textbf{0.873} & 1.26 & 1.56 & & 0.897 & 1.26 & 1.33 & & 0.813 & 2.59 & 1.86 \\
    $+$ ExpEnhance (ours)  & & \textbf{0.873} & \textbf{1.37} & \textbf{1.57} & & \textbf{0.887} & \textbf{1.43} & \textbf{1.41} & & \textbf{0.798} & \textbf{2.96} & \textbf{1.92} \\
    
    \midrule
    
    Gemini-3.5-Flash & & 0.796 & 2.81 & 1.88 & & 0.902 & 1.07 & 1.45 & & 0.812 & 2.43 & 1.81\\
    $+$ CFD & & 0.741 & 3.89 & 2.04 & & 0.794 & 2.64 & 1.88 & & 0.687 & 5.07 & 2.41 \\
    $+$ MoC  & & 0.687 & \textbf{6.90} & 2.25 & & 0.757 & 3.50 & 2.12 & & 0.657 & 6.57 & 2.56   \\
    $+$ ExpEnhance (ours) & & \textbf{0.681} & 6.87 & \textbf{2.36} & & \textbf{0.748} & \textbf{3.77} & \textbf{2.21} & & \textbf{0.641} & \textbf{7.12} & \textbf{2.61} \\ 
    
    \bottomrule
    \end{tabular}
    \caption{Experiments of two open-source LLMs and two proprietary LLMs on the proposed three real-world benchmarks, with $k{=}10$ outputs per task, which reflect the maximum patience of users. \textbf{Bold} text denotes the best result per block.}
    \label{tab1.main}
\end{table*}

\subsection{Exploratory Decoding}
\label{sec:explore}

At inference time, we vectorize each concept-specific block as
$\mathbf{u}_i=\mathrm{vec}(\mathbf{s}_i)\in\mathbb{R}^{D}$, where
$D=n_s d$, and treat these vectors as anchors in a continuous behavioral concept space. Inspired by task arithmetic and activation steering~\cite{ilharcoediting,turner2024steering,zou2023representation}, we treat the difference between two prototypes as a candidate behavioral offset that can be transferred to another anchor. Effective exploration then requires three additional design choices: which regions to sample (density-aware),
how far to move (radius calibration), and which candidates to retain (quality and diversity selection). Let
$\bar{\mathbf{u}}=\frac{1}{N}\sum_{i=1}^{N}\mathbf{u}_i$
denote the prototype center, and let $\mathcal{N}_\kappa(i)$ be the set of $\kappa$ nearest anchors to $\mathbf{u}_i$. Exploration proceeds in four stages.


\noindent\textbf{1) Density-aware synthesis.} 
To emphasize underexplored regions, we assign each anchor a density-aware sampling probability
$\pi(i)\propto\|\mathbf{u}_i-\mathbf{u}_i^{(\kappa)}\|$, where
$\mathbf{u}_i^{(\kappa)}$ denotes its $\kappa$-th nearest neighbor. We then sample
$a,i\sim\pi$, select $j\in\mathcal{N}_\kappa(i)$, and synthesize
a candidate by an extrapolation operation: $\hat{\mathbf{u}}=\mathbf{u}_a+\gamma(\mathbf{u}_j-\mathbf{u}_i)$,
where $\gamma$ controls the exploration magnitude. This extrapolation transfers the local behavioral offset $\mathbf{u}_j-\mathbf{u}_i$ to another anchor $\mathbf{u}_a$, producing novel combinations not represented by the seed prototypes.


\noindent\textbf{2) Radius calibration.} 
Extrapolation may place candidates far beyond the empirical scale of the learned prototypes, where their conditioning behavior becomes unreliable. We therefore project each candidate onto a radius sampled from the prototype distribution:
\begin{equation}
\hat{\mathbf{u}}
\leftarrow
\bar{\mathbf{u}}
+
r\,
\frac{\hat{\mathbf{u}}-\bar{\mathbf{u}}}
{\|\hat{\mathbf{u}}-\bar{\mathbf{u}}\|},
\qquad
r\sim
\mathrm{U}
\left(
\{\|\mathbf{u}_p-\bar{\mathbf{u}}\|\}_{p=1}^{N}
\right).
\label{eq:norm}
\end{equation}
This calibration preserves the explored direction while matching its distance from the center to the empirical radial distribution of the prototypes. As shown in Table~\ref{tab2:ablation}, removing it substantially reduces the proportion of valid outputs.


\noindent\textbf{3) Subspace filtering and diversity selection.}
From an over-generated pool of $m\cdot k$ radius-calibrated candidates, we first remove vectors that deviate most from the empirical prototype subspace. Specifically, we fit PCA to the set of prototype anchors and compute the reconstruction error using the top $\ell$ principal components. We discard the $10\%$ of candidates with the largest reconstruction errors. Among the remaining candidates, we greedily select $k$ vectors using farthest-point sampling, initialized with the candidate farthest from the pool centroid. Because both filtering and selection occur before decoding, this procedure avoids the additional generation cost of output-level re-ranking and does not select candidates based on their generated texts, avoiding hack the metrics.


\noindent\textbf{4) Decoding.} 
Each selected vector is reshaped into
$\hat{\mathbf{s}}=\mathrm{reshape}(\hat{\mathbf{u}})
\in\mathbb{R}^{n_s\times d}$ and combined with prefix and suffix to form the explored soft prompt
$\hat{\mathbf{z}}=[\mathbf{b};\hat{\mathbf{s}};\mathbf{e}]$.
The frozen backbone then generates one output for each $\hat{\mathbf{z}}$. For a fair comparison, all conditioned methods use the same task template (prompts) and decoding hyper-parameters. Diversity is thus driven by structured exploration of the concept space rather than token-level sampling tricks. The geometric synthesis and selection steps run on CPU and add negligible overhead relative to LLM decoding.


\subsection{Exploratory Enhancement}
\label{sec:enhance}
Proprietary models do not support direct injection of learned soft prompts. We therefore introduce Exploratory Enhancement (ExpEnhance), which externalizes the behaviors induced by explored soft prompts into textual surrogates and transfers them to proprietary models through in-context conditioning. ExpEnhance consists of two steps.

\noindent\textbf{1) Externalization.} We use an open-source explorer model to explore $\hat{\mathbf{z}}_j$, and then greedily decodes a shared identity probe, such as ``Please briefly introduce yourself,'' to produce a compact textual surrogate $t_j$ of the induced behavior. Greedy decoding are used to ensures that all diversity originates from exploration, not from sampling noise.

\noindent\textbf{2) Conditioning-side selection.}
For each task, we construct a pool of textual concepts comprising $k$ explored surrogates $\{t_j\}$ and $k$ seed concepts $\{c_i\}$. Then, we embed all candidates and greedily farthest-point select the $k$ most mutually distant ones. The above selection is performed on the concept pool, \textit{i.e.}, the input side, rather than the output side, to ensure the fairness, so it won't hack the evaluation metrics. ExpEnhance requires only system-prompt access and can also be applied to both open-source and  proprietary models.

\section{Experiments}
\label{sec:exp}

\subsection{Experimental Setup}

\noindent\textbf{Backbones.} We evaluate the proposed ExpDecode and ExpEnhance on two open-source backbones, Qwen3-8B~\cite{yang2025qwen3} and LLaMA3-8B-Instruct~\cite{touvron2023llama}, and ExpEnhance only on two proprietary backbone, GPT-5.4~\cite{singh2025openai} and Gemini-3.5-Flash~\cite{team2023gemini}. For the proprietary model experiments, the explorer model used to learn prototypes and decodes textual surrogates is Qwen3-8B. 

\noindent\textbf{Datasets and protocols.} The raw data of the proposed ProDesign, PersonaQA and AdCreate come from the real-world user data and business scenarios, which have been properly authorized and anonymized for academic research. We use 10\% tasks as validation set for hyper-parameter selection and the rest 90\% for evaluation. Prototype self-distillation uses randomly synthesized $100\times100$ data generated for each dataset by the corresponding LLMs, where behavioral patterns matter more than output quality. All methods generate $k{=}10$ outputs per task under identical decoding with default temperature=$1.0$, top-$p$=$0.95$, top-$k$=$100$. The embedding model we use is Qwen3-Embedding-4B~\cite{zhang2025qwen3}. Validity and compliance are judged by Gemini-3.5-Flash for all methods, which returns 0 or 1 and be used as quality filter for generated outputs. Util$_{10}$ is order-sensitive and reported in each method's native decoding order.

\noindent\textbf{Prototypes and exploration setup.} We generate $N{=}100$ prototypes by default. The lengths of soft prompt are set to $n_b{=}n_e{=}2$ and $n_s{=}8$ for PersonaQA and $n_b{=}n_e{=}1$, $n_s{=}4$ for ProDesign and AdCreate, because persona contains richer information and thus need more soft prompts. Prototype training uses AdamW (lr $5{\times}10^{-3}$, batch $8$), $5$ joint epochs plus at most $200$ per-concept refinement steps with early stopping. This one-time, domain-level training
takes approximately 6 to 12 hours on a single GPU. Exploration defaults are $\kappa{=}3$, $m{=}5$, $\gamma\sim U(0,s=1)$ and $\ell{=}16$. Since validation set is relatively smaller, we repeatedly sample each validation task 10 times to get more stable results for hyper-parameter finetuning. More details will be given in Appendix.

\noindent\textbf{Baselines.} We adopt two sampling methods and
two prompt-based diversification families across backbones. 1) min-$p$~\cite{nguyen2025turning} with temperature $\tau{=}2$ dynamically filters low-probability tokens based on model confidence. 2) $p$-less~\cite{tan2026pless} with $\tau{=}2$ dynamically truncates tokens using the full probability distribution, which aims for quality rather than diversity. 3) Concept-First Diversification (CFD) methods first generate discrete textual concepts and then condition the final response on them~\cite{wong2025simplestrat,lu2022partner}. 4) Mixture of Concepts (MoC)~\cite{lee2025generating} further asks the model to generate a pool of mutually distinct concepts in one pass, then conditions one output on each. For fair comparison, our re-implementations share the same template prompt per backbone for all conditioned methods, including ours, so gains aren't from prompt engineering. 

\begin{table}[t]
\centering
\fontsize{8}{9}\selectfont
\setlength{\tabcolsep}{4pt}
\begin{tabular}{l c c c}
\toprule
Configuration & MPCS$\downarrow$ & Dist$_{10}\!\uparrow$ & Util$_{10}\!\uparrow$ \\
\midrule
\multicolumn{4}{l}{ExpDecode (LLaMA3-8B)} \\
\quad full method            & 0.776 & \textbf{3.51} & \textbf{1.93} \\
\quad w/o density-aware synthesis & 0.775 & 3.39 & 1.83 \\
\quad w/o radius calibration & \textbf{0.764} & 3.20 & 1.58 \\
\quad w/o quality and diversity selection & 0.776 & 3.31 & 1.69 \\
\midrule
\multicolumn{4}{l}{ExpEnhance (Gemini-3.5-Flash)} \\
\quad full method (mixed pool, farthest) & \textbf{0.740} & \textbf{3.95} & \textbf{2.44} \\
\quad random selection  & 0.757 & 3.41 & 2.11 \\
\quad explored surrogates only    & 0.749 & 3.75 & 2.19 \\
\quad seed concepts only       & 0.749 & 3.71 & 2.17 \\
\bottomrule
\end{tabular}
\caption{Component ablations on PersonaQA val split.}
\label{tab2:ablation}
\end{table}

\subsection{Experimental Results}

\noindent\textbf{Main results.} Table~\ref{tab1.main} demonstrates that ExpDecode notably increases all three metrics for two open-source models and ExpEnhance transfers these gains to proprietary models. These results indicate that continuous behavioral-space exploration discovers valid generation modes beyond those covered by direct decoding or discrete textual concepts. 
min-$p$ has better Dist$_{10}$ and worse Util$_{10}$ in LLama3-8B on ProDesign, highlighting the inherent trade-off between diversity and output utility in sampling-based methods.
We also observe that GPT-5.4 performs worse overall than Gemini-3.5-Flash, further corroborating our finding in Figure~\ref{fig1:teaser}(b). Another observation is that larger models tend to exhibit smaller performance gains, possibly because stronger alignment pulls their performance back toward the baseline. More detailed analyses and visualizations of the continuous behavioral space are provided in the Appendix.

\begin{table}[t]
\centering
\begin{tabular}{lcc}
\toprule
Benchmark & Direct sampling & ExpDecode \\
\midrule
ProDesign & 24\% & 76\% \\
PersonaQA & 8\%  & 92\% \\
AdCreate  & 30\% & 70\% \\
\midrule
Overall   & 20.7\% & 79.3\% \\
\bottomrule
\end{tabular}
\caption{Winning ratios from 5 volunteer raters' preference (10 tasks per benchmark, 50 votes per benchmark; forced choice between two anonymized sets of 5 responses shown in randomized left-right order).}
\label{tabA3:human_eval}
\end{table}

\noindent\textbf{Ablation studies.} In Table~\ref{tab2:ablation}, we validate the effectiveness of each component in ExpDecode. For ExpEnhance, the mixed pool outperforms both seed-only and explored-only pools, showing that explored surrogates provide complementary information across models and confirming the effectiveness of continuous behavioral-space exploration.

\noindent\textbf{Human Evaluation.} We also built a web-based platform for collecting human preferences. Details of the platform will be given in the appendix. We recruited 5 volunteers, each of whom compared the two sets of answers (left \textit{vs.} right, each have 5 different sampled answers) on 10 sampled tasks per benchmark. The results in Table~\ref{tabA3:human_eval} demonstrate the effectiveness of the ExpDecode over direct-sampling baseline under Qwen3-8B in all three benchmarks.

\subsection{Discussion and Limitations}
Our results suggest that behavioral-space exploration complements model scaling and conventional sampling for open-ended creative tasks. 
Nevertheless, two limitations remain. First, learning soft-prompt prototypes requires one-time domain-specific training and access to an open-source model. ExpEnhance may lose information or introduce transfer mismatch. Second, the current benchmarks cover only three creative domains, leaving generalization to long-form, multimodal, and safety-critical tasks unexplored. 
\section{Conclusion}
\label{sec:conclusion}

In this paper, we identify limited response diversity as a fundamental challenge for open-ended LLM generation. To address the limitations of token-level sampling and discrete concept prompting, we introduce Exploratory Decoding to explores novel directions in a continuous behavioral space, together with ExpEnhance to transfer explored behaviors through in-context conditioning for proprietary models. Across three multilingual benchmarks and four backbones, our methods consistently improve diversity and utility over baselines. Ablations validate the contribution of each component, while visualizations show that explored concepts expand clustered behavioral regions without drifting into noise. These findings establish continuous behavioral-space exploration as a practical complement to model scaling, enabling LLMs to provide broader, valid, and more useful alternatives for real-world creative applications.

\section*{Acknowledgments}
This work was partially supported by the National Natural Science Foundation of China (NSFC) under Grant No.~62606371 and by the Fundamental Research Funds for the Central Universities at Tongji University under Grant No.~22120260376 and by the Joint Research Project with Tezign Technology on Generative Artificial Intelligence Technology.

\bibliography{aaai2027}

\clearpage

\appendix

\appendix

\section{Appendix}
This supplementary material provides the following additional information: (1) extended dataset details; (2) additional implementation details; (3) additional experimental results; and (4) additional qualitative visualizations.

\section{Extended Dataset Details}
In this paper, we propose three datasets: Product Design (ProDesign), Persona-based Question Answering (PersonaQA), and Advertising Creation (AdCreate). We will give more details of these dataset in this section.

\subsection{Dataset Collection Pipeline}
\begin{figure*}[t]
    \centering
    \includegraphics[width=\textwidth]{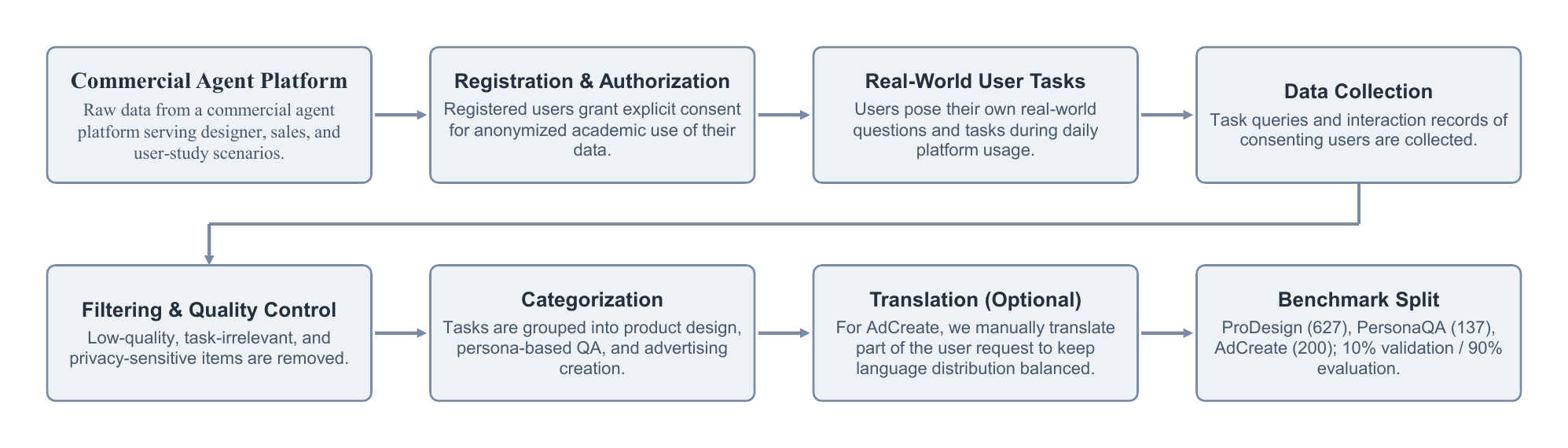}
    \caption{Overview of the dataset collection pipeline. Raw data are collected from a commercial agent platform serving designer, sales, and user-study scenarios, where registered users grant explicit authorization for anonymized academic use of their data and pose real-world open-ended tasks during daily usage. The collected queries then undergo filtering and quality control, are categorized into three task families, apply optional language translation, and are finally split into the ProDesign, PersonaQA, and AdCreate benchmarks.}
    \label{figA1:pipeline}
\end{figure*}

To better understand how we collect our data from a real-world user application, we illustrates the pipeline used to construct the proposed benchmarks in Figure~\ref{figA1:pipeline}: 
\textbf{1) Commercial agent platform.} All raw data originate from a commercial LLM-agent platform that serves professional workflows in different scenarios: product design, sales/advertising, and user study (we only use these three scenarios, as they are better organized, we may expand the scale of scenarios in the future, depending on the impact of our datasets). 
\textbf{2) Registration and authorization.} Every contributing user is registered on the platform and explicitly grants authorization for their data to be used in anonymized form for academic research. \textbf{3) Real-world user tasks.} During daily usage, users pose their own real-world questions and tasks to the platform, reflecting genuine professional needs rather than synthetically constructed prompts.
\textbf{4) Data collection.} Task queries and the associated interaction records of consenting users are collected from the platform.
\textbf{5) Filtering and quality control.} We discard low-quality or unintelligible queries, tasks unrelated to the three target scenarios, and any items containing privacy-sensitive information.
\textbf{6) Categorization.} The remaining tasks are organized into three categories of high-value open-ended applications: product design, persona-based question answering, and advertising creation. We further organize each dataset into several sub-categories indicating the topics as illustrated in Figure 3 of the main paper.
\textbf{7) Translation (Optional).} For AdCreate, we manually balance both the topic subcategory and language distributions. To balance the languages, we translate selected Chinese tasks into English and selected English tasks into Chinese until the two language subsets contain an equal number of tasks.
\textbf{8) Benchmark split.} Finally, we obtain the curated tasks form the three benchmarks used in the paper: ProDesign (627 tasks), PersonaQA (137 questions distilled from 23 focus-group discussions and 48 user-research studies), and AdCreate (200 tasks). We further divided each dataset into a 10\% validation split for hyper-parameter selection and a 90\% evaluation split.

\subsection{Raw Data Format}
Because the three proposed datasets are derived from different tasks and agent applications on our agent platform, they are organized using different data formats. Details are provided below:

\textbf{1) ProDesign.} The Product Design dataset is organized in json format, with each task represented as a separate dictionary containing the following fields: `study\_token` is a unique task identifier; `original\_message` is the user’s original input after anonymization (without other changes); `rewritten\_request` is a re-organized version of the request produced by the platform agents and used as the task-description prompt in our experiments; and `product\_description` is an extracted description of the product requested by the user.

\textbf{2) PersonaQA.} The Persona-based Question Answering dataset is constructed from two types of user-study tasks: i) user-research studies (48), in which a user submits a real research question and selects an agent persona to generate a response; and ii) focus-group discussions (23), in which a user selects multiple agents with distinct personas and conducts a group discussion around one or more user-provided questions. Accordingly, the raw data are stored in two json formats. The first contains a unique study ID, the study title, the selected agent persona description, and a sequence of question-answer messages beginning with the user-provided question or topic as the instruction. The second contains a discussion ID, the discussion-topic instruction, descriptions of the selected agent personas, and a sequence of dialogue messages consisting of moderator questions and persona-specific responses. The raw data will be further processed into 137 subjective questions.

\textbf{3) AdCreate.} The Advertising Creation dataset is provided in CSV format as a list of questions. It contains 200 advertising poster creation tasks, which we re-formulate as text-based advertising-copy generation tasks for our experiments. The dataset is manually balanced across 10 topic subcategories, each containing 20 prompts: 10 in Chinese and their 10 corresponding English versions. We use GPT-5.4 for translation to ensure that each task is available in both languages.

\begin{figure}[tp]
    \centering
    \includegraphics[width=\linewidth]{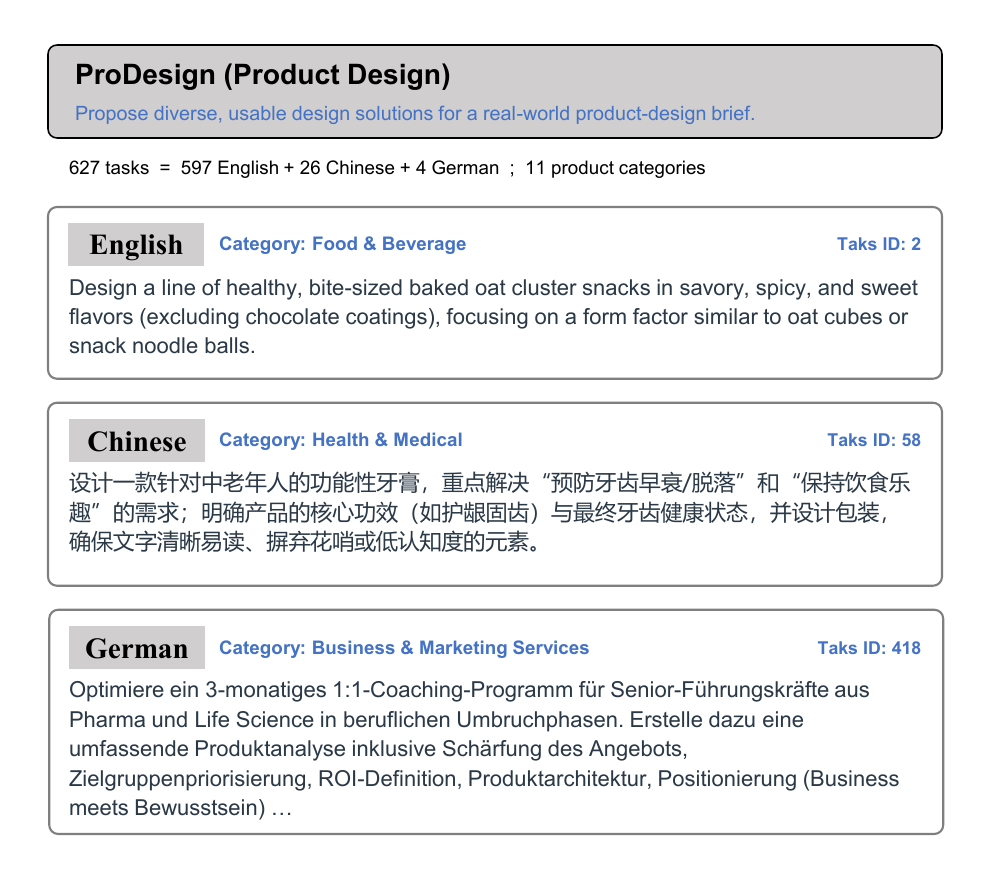}
    \caption{Representative tasks from the ProDesign benchmark. One example is shown for each of the three languages.}
    \label{figA2:prodesign_examples}
\end{figure}

\subsection{Dataset Examples}
\begin{figure}[tp]
    \centering
    \includegraphics[width=\linewidth]{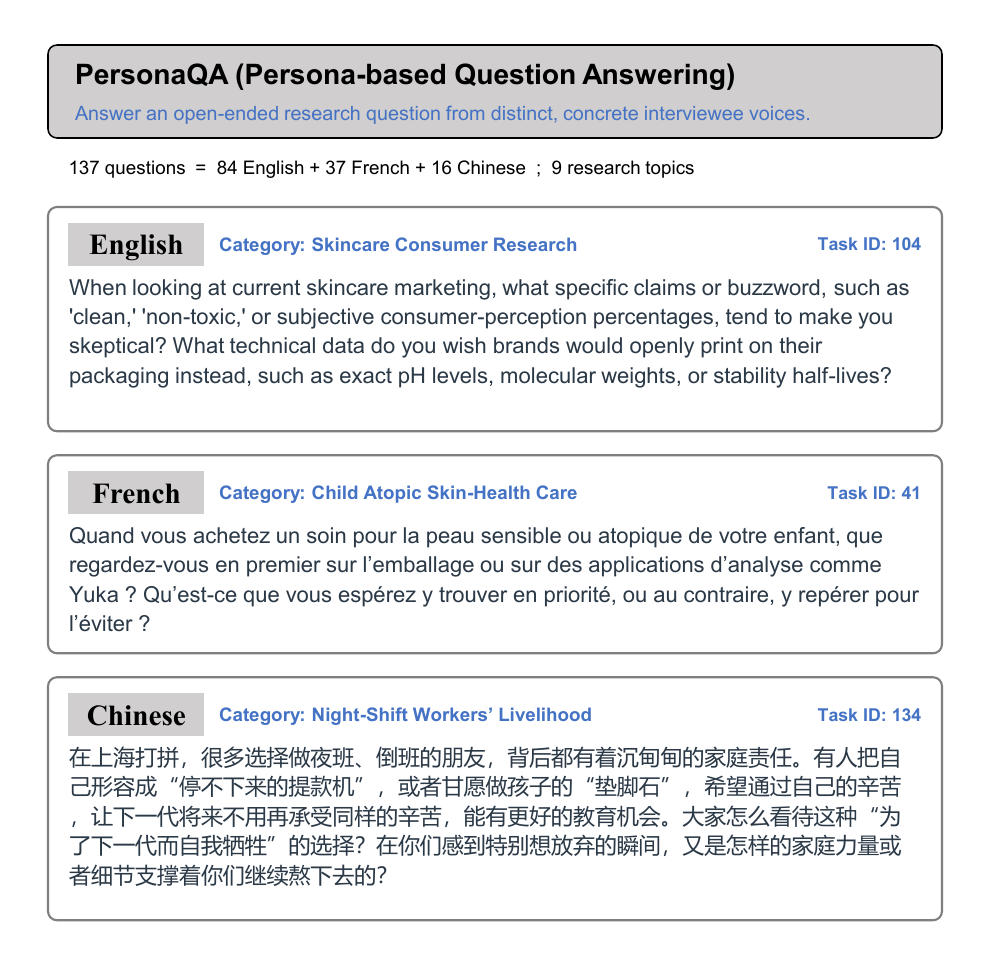}
    \caption{Representative questions from the PersonaQA benchmark, one for each of the three languages.}
    \label{figA3:personaqa_examples}
\end{figure}

\begin{figure}[tp]
    \centering
    \includegraphics[width=\linewidth]{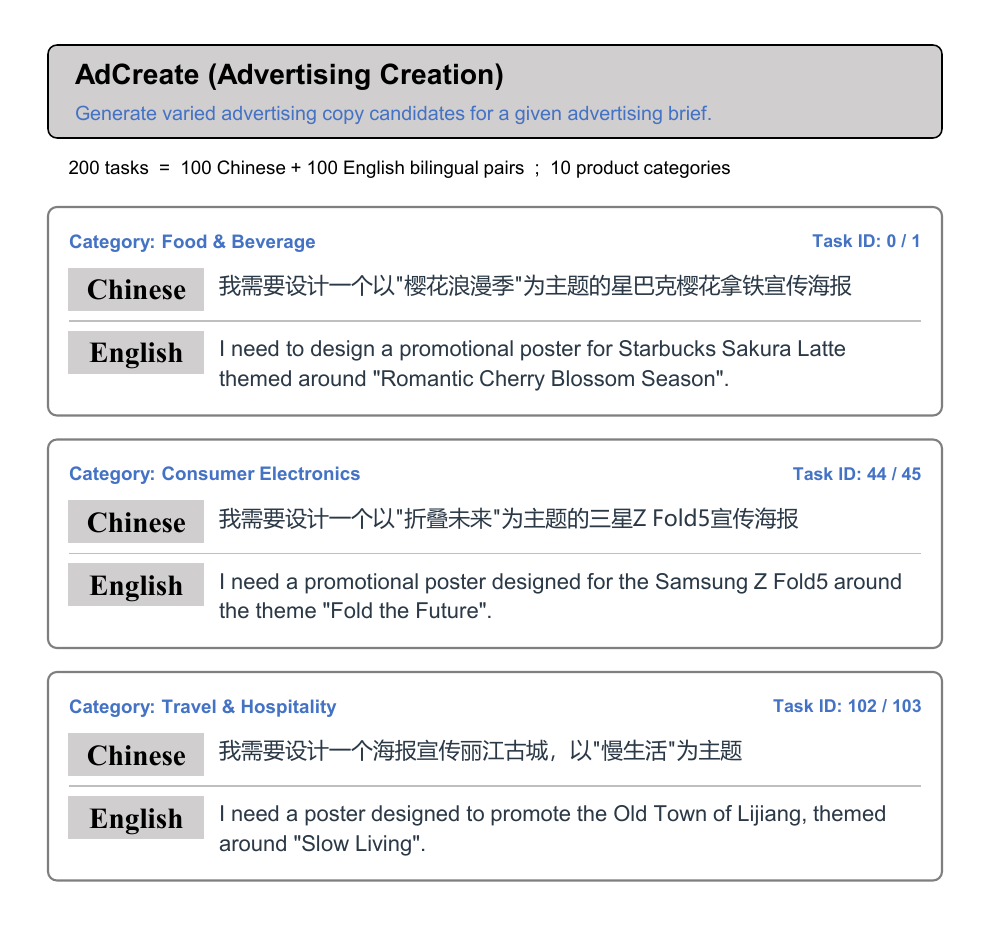}
    \caption{Representative tasks from the AdCreate benchmark. Each card shows a Chinese-English bilingual pair sharing identical semantics.}
    \label{figA4:adcreate_examples}
\end{figure}

Figure~\ref{figA2:prodesign_examples}, \ref{figA3:personaqa_examples}, and~\ref{figA4:adcreate_examples} show representative tasks from the three benchmarks, illustrating both the multilingual nature of the data and the breadth of task categories; task ID refer to positions in the released data files. \textbf{ProDesign} consists of 627 real-world product-design briefs (597 English, 26 Chinese, and 4 German) spanning 11 product categories such as AI and software tools, food and beverage, and health and medical products. \textbf{PersonaQA} consists of 137 open-ended research questions (84 English, 37 French, and 16 Chinese) distilled from 23 focus-group discussions and 48 user-research studies, covering 9 research topics that range from skincare consumer research to the livelihood of night-shift workers. \textbf{AdCreate} contains 200 advertising briefs organized as 100 Chinese-English bilingual pairs that are evenly distributed over 10 advertised-product categories; the two sides of each pair share identical semantics. Briefs that are too long are truncated in the figures for display simplification.

\subsection{Prototype Self-Distillation Training Data}
Figure~\ref{figA5:distill_data} shows the data used to distill soft-prompt prototypes, taking PersonaQA as an example (ProDesign and AdCreate follow the same recipe with their own seed pools of product-design directions and advertising-copy styles). For each of the 100 seed personas $c_i$, the frozen backbone is conditioned on $c_i$ via a fixed role-play system prompt and answers 100 questions randomly drawn from an interview-question pool (different from the evaluation question pool), yielding $D_i=\{(x_j, y_{ij})\}$ with $y_{ij}=\mathrm{LLM}_{\theta}(c_i, x_j)$ sampled under the same default decoding configuration (temperature=$1.0$, top-$p$=$0.95$, top-$k$=$100$). An identity-probe pair (``Please briefly introduce yourself\dots'' paired with the seed description itself) is appended to each $D_i$: it anchors the soft prompt to the seed identity and later allows an explored soft prompt to be externalized into a textual surrogate by greedily decoding the same probe.

We emphasize that this corpus, by construction, cannot hack our evaluation objective. \textbf{1) Self-generated targets}: every answer is sampled from the frozen backbone itself; no human reference, external model output, or curated ``good'' answer is involved, so the soft prompts can only re-express behaviors the backbone already possesses. \textbf{2) Objective-agnostic supervision}: training uses plain next-token cross-entropy for behavior cloning; no diversity metric, embedding similarity, or any quantity from our evaluation protocol appears in the loss. \textbf{3) Disjoint questions}: for PersonaQA, the dialogue questions come from a separate AI-generated pool of 2181 interview questions with zero verbatim overlap with the 137 evaluation questions. \textbf{4) Content-irrelevant usage}: the synthesized answers are never released, evaluated, or reused; each $D_i$ serves solely to compress the textual conditioning $c_i$ into a soft prompt $s_i$ that reproduces the same concept-conditioned behavior, and behavioral patterns matter more than output quality.

\section{Additional Implementation Details}

\subsection{Experimental Environment}
All experiments are conducted on a single NVIDIA A100 SXM4 80GB GPU. Although multiple GPUs can be used to accelerate the experiments, only one GPU is required. The software environment consists of Python 3.11, PyTorch 2.10.0+cu128, and Transformers 5.10.2.

\begin{figure}[tp]
    \centering
    \includegraphics[width=\linewidth]{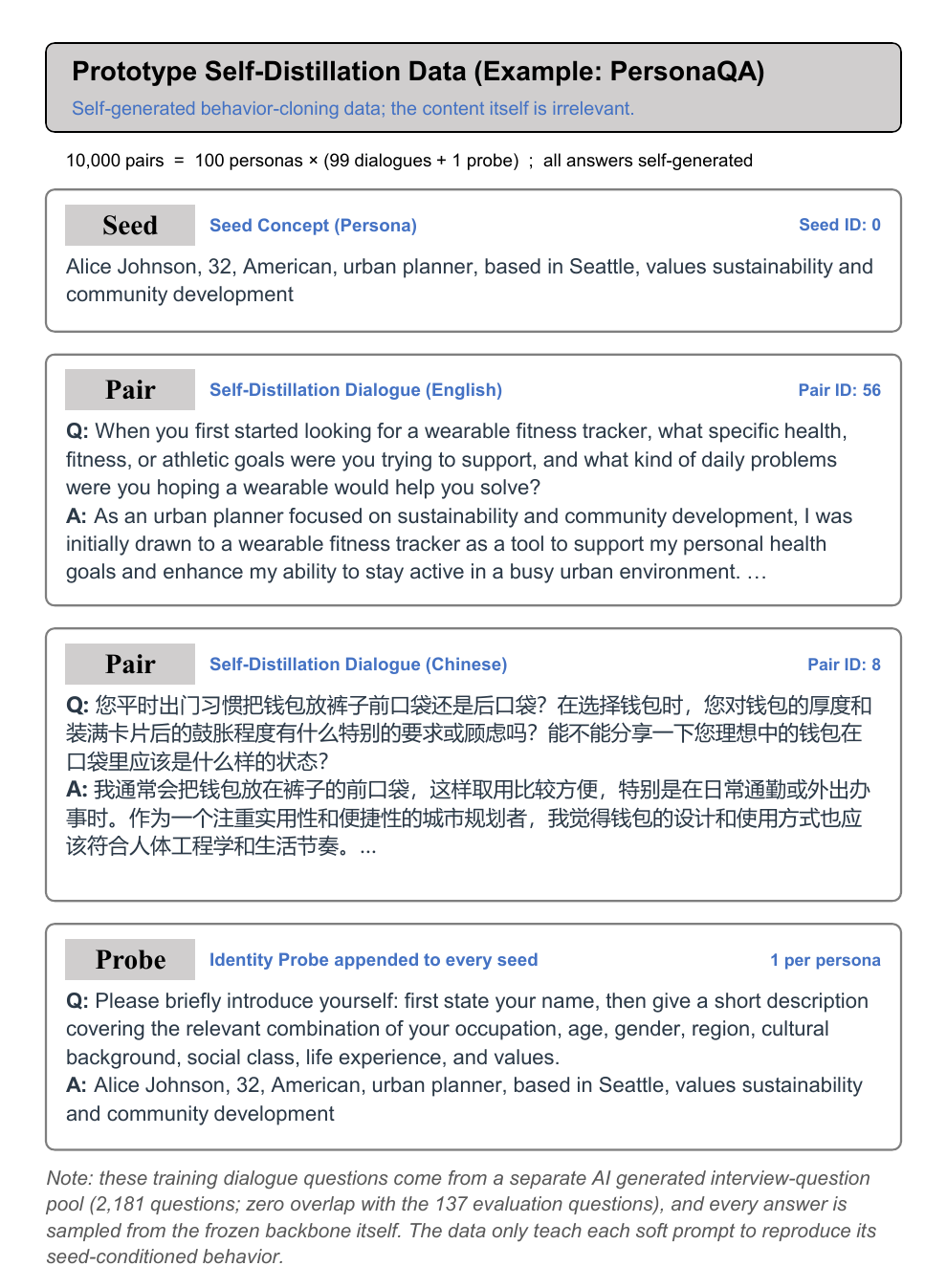}
    \caption{Prototype self-distillation training data, illustrated with PersonaQA. }
    \label{figA5:distill_data}
\end{figure}

\subsection{Definition of Vendi Score}
In the revised metric Util$_k$ of the main paper, the additional information introduced by each new generated result is defined by the marginal gain on Vendi Score. The definition of Vendi Score comes from \citet{dan2023vendi}:
\begin{equation}
    \mathrm{VS}(S)=\exp\!\Big(\!-\!\sum\nolimits_{j}\lambda_j\log\lambda_j\Big),
\end{equation}
where $\{\lambda_j\}$ are the eigenvalues of the normalized similarity matrix $S/n$ for $n$ valid outputs, satisfying $\sum_j\lambda_j=1$. We define $\mathrm{VS}(\emptyset)=0$ and let $S_{1:i}$ denote the similarity matrix of the first $i$ outputs. The marginal novelty contributed by $y_i$ is
$\nu_i = \max\!\left(\mathrm{VS}(S_{1:i}) - \mathrm{VS}(S_{1:i-1}), 0 \right).$

\begin{figure}[tp]
    \centering
    \includegraphics[width=\linewidth]{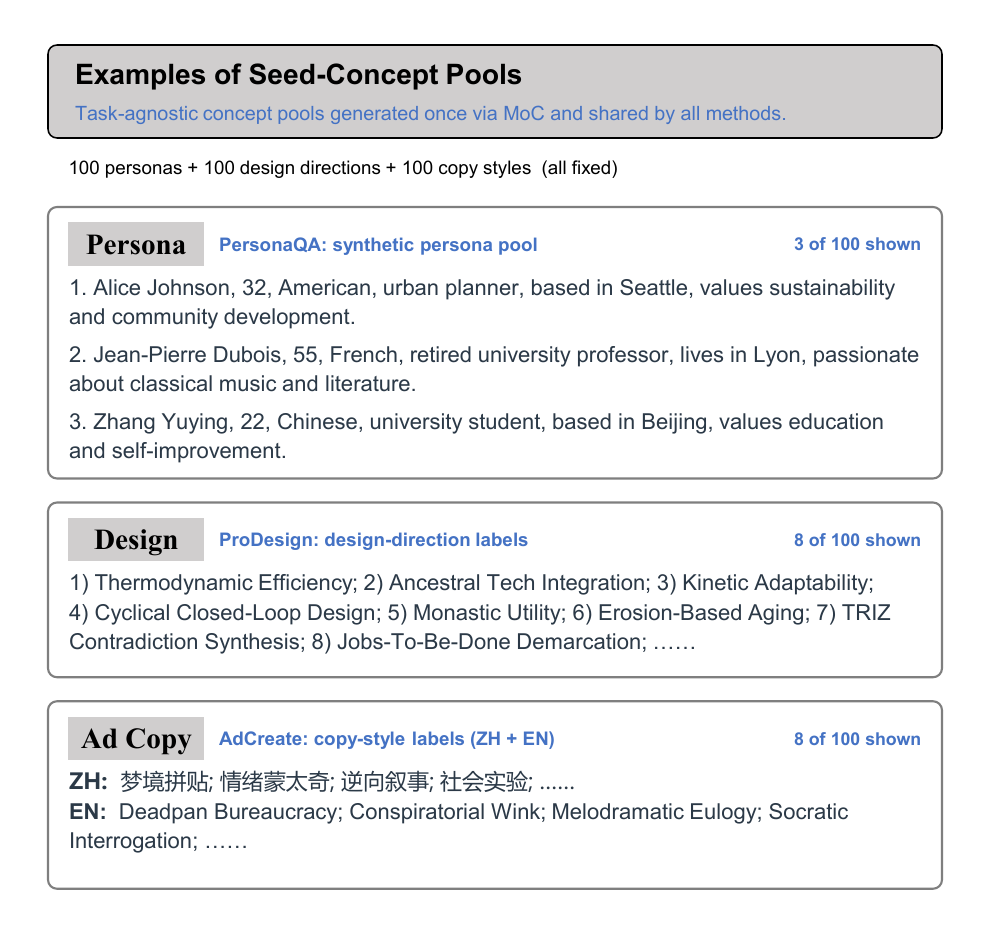}
    \caption{Examples from the three frozen seed-concept pools.}
    \label{figA7:seed_pools}
\end{figure}

\subsection{Construction of the Seed-Concept Pools}
The main paper learns soft-prompt prototypes from a pool of seed concepts but omits how these pools are constructed. We construct them with exactly the concept-elicitation procedure of the Mixture-of-Concepts baseline (MoC)~\cite{lee2025generating}: an LLM is prompted to return, in a single pass, a list of mutually distinct and task-agnostic concepts, and repeat until reach all $N$ concepts. At prompt level, each time shows the already-collected entries as an avoid-list, until $N$ case-insensitively distinct concepts are gathered. The only difference from the MoC baseline is that the pool is generated once, offline, and task-agnostically, then frozen, whereas MoC generates its concepts at inference time. The examples of seed-conept pools are shown in Figure~\ref{figA7:seed_pools}.

Specifically, the PersonaQA pool contains 100 synthetic personas, each specified as a social identity combining occupation, age, gender, region, cultural background, social class, life experience, and values (e.g., the persona shown in Figure~\ref{figA5:distill_data}); the ProDesign pool contains 100 short English design-direction labels, focusing on difference areas (\textit{e.g.}, design philosophies, innovation methodologies, etc.) to avoid collapse onto a few directions; and the AdCreate pool contains 100 textual copy-style labels, all restricted to the conceptual style of the ad copy rather than any visual attribute.
The conditioning-side selection of ExpEnhance draws its seed candidates from this pool, and ExpDecode distills its soft-prompt prototypes from the same pool. Note that the improvements of ExpDecode cannot be attributed to a better or larger concept pool; as the behavioral-space visualization in the main paper shows, although these seeds are textually distinct yet they cluster into a few narrow behavioral centers, and our gains come from exploring the continuous behavioral space beyond this shared starting point.

\subsection{Details of Soft Prompt Prototype Optimization}
Beyond the learning parameters mentioned in the main paper, the following details complete the prototype-learning recipe.

Each prototype is assembled as $[\,b;\,s_i;\,e\,]$: a prefix $b$ and suffix $e$ ($K$ virtual tokens each) shared by all seeds, plus per-seed tokens $s_i$ ($K{=}2$ with $8$ per-seed tokens for PersonaQA; $K{=}1$ with $4$ for ProDesign and AdCreate). The assembled block replaces the literal seed text in the same conditioning template that synthesized the self-distillation data, so prototypes are distilled in the exact harness later used for generation. Each $s_i$ is initialized from the token embeddings of its own seed description (cycled to length), while $b$ and $e$ are initialized from random vocabulary-token embeddings; soft prompts are fp32 parameters spliced into the frozen bf16 backbone. The loss is next-token cross-entropy on the target span only, with the chat end-of-turn token appended; targets longer than $768$ tokens ($1{,}536$ for ProDesign) are dropped rather than truncated, and the identity-probe anchor is always routed into the training split.

\begin{figure}[tp]
    \centering
    \includegraphics[width=\linewidth]{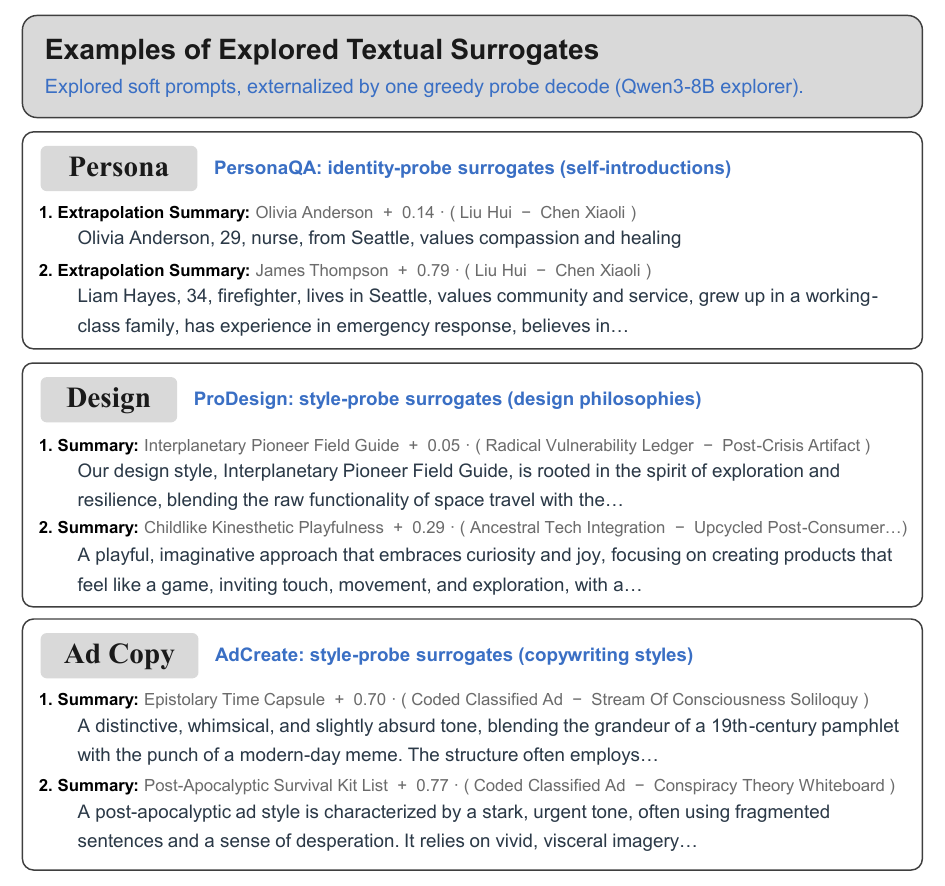}
    \caption{Examples of ExpEnhance surrogate generation: note that the extrapolation operation used to generate soft prompt prototypes are simplified as operating on a few summary words in this figure (these words are only summarizations and may not exactly equal to the original seed concept.)}
    \label{figA9:surrogate_example}
\end{figure}

The two stage learning are as follows: Stage~1 jointly optimizes $b$, $e$, and all $\{s_i\}$ on pooled, shuffled minibatches for $5$ full epochs; Stage~2 freezes $b$ and $e$ and refines each $s_i$ on its own seed's data for at most $200$ steps with early stopping (a per-seed $10\%$ held-out split evaluated every $25$ steps, patience $5$, minimum improvement $2\times10^{-3}$, best checkpoint restored). Both stages use AdamW with a peak learning rate of $5\times10^{-3}$ and zero weight decay, linear warmup over the first $10\%$ of steps, cosine decay to a $20\%$ floor, and gradient-norm clipping at $1.0$. The batch size is $8$ ($4$ for ProDesign, whose proposals are longer), the random seed is fixed to $42$.

\subsection{Details of ExpEnhance Surrogate Generation}
Surrogates are decoded by the open-source explorer (Qwen3-8B): each explored soft prompt $\hat{z}_j$ is spliced into its training-time conditioning template, and a fixed probe is greedily decoded for at most $128$ new tokens, then collapsed to a single line. For PersonaQA the probe is the trained identity question (``Please briefly introduce yourself\dots''), so the surrogate is a self-introduction. Greedy decoding ensures that the diversity of the surrogate pool originates solely from exploration.
For conditioning-side selection, the $k$ explored surrogates and $k$ seed concepts are embedded with Qwen3-Embedding-4B, and the $k$ most mutually distant candidates are chosen by greedy farthest-point selection on their cosine-similarity matrix. Selection operates purely on concept text, never on generated outputs, so it cannot directly optimize the output-space diversity metrics; each selected concept then conditions exactly one output through the same task template shared by all concept-based baselines, and proprietary models receive only these textual surrogates (never soft prompts or embeddings). Examples can be seen in Figure~\ref{figA9:surrogate_example}.

\section{Additional Experimental Results}

\subsection{Continuous Behavioral Space Visualization}
\begin{figure}[t]
    \centering
    \includegraphics[width=\linewidth]{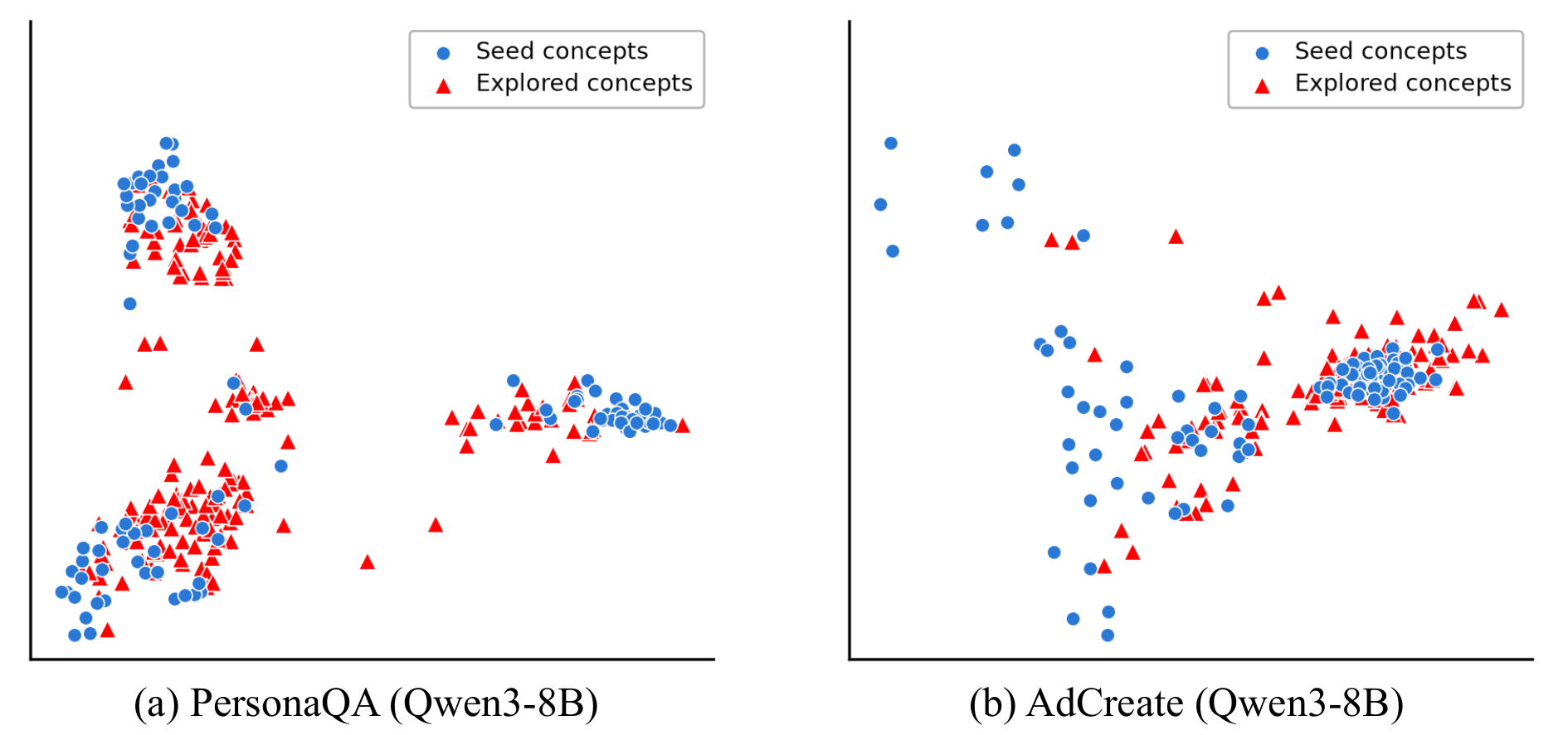}
    \caption{2D Visualization of Continuous Behavioral Spaces}
    \label{fig5:visualization}
\end{figure}

Figure~\ref{fig5:visualization} visualizes the continuous behavioral space by projecting prototypes into 2D space using PCA. Although seed concepts are textually distinct, as they are generated by Mixture of Concepts, they often cluster around few narrow behavioral centers, highlighting the limitations of prompt-based exploration. In contrast, our explored concepts expand cluster boundaries while remaining in valid regions rather than drifting into noise. More ablation studies and visualization results will be given in Appendix.

\subsection{Metric Design Study}

\begin{table}
\fontsize{8}{9.5}\selectfont
\setlength{\tabcolsep}{4pt}
\begin{tabular}{l cc cc}
\toprule
& \multicolumn{2}{c}{Qwen3-PersonaQA} & \multicolumn{2}{c}{all PersonaQA cells} \\
& \multicolumn{2}{c}{\footnotesize(7 methods)} & \multicolumn{2}{c}{\footnotesize(22 methods)} \\
\cmidrule(lr){2-3}\cmidrule(lr){4-5}
Novelty axis & valuable & hard-cut & valuable & hard-cut \\
\midrule
Vendi (ours) & $+0.90$ & $+0.80$ & $+0.90$ & $+0.75$ \\
DPP volume & $+0.88$ & $+0.76$ & $+0.88$ & $+0.71$ \\
Max-cosine (prior work) & $+0.86$ & $+0.74$ & $+0.87$ & $+0.69$ \\
Joint (geo. mean) & $+0.82$ & $+0.70$ & $+0.83$ & $+0.64$ \\
Self-BLEU & $+0.49$ & $+0.42$ & $+0.53$ & $+0.42$ \\
\bottomrule
\end{tabular}
\caption{The experiments demonstrate why we choose Vendi Score are our information metric in Util$_k$ calculation.}
\label{tabA1:util_score}
\end{table}

The core metric Util$_k$ (Eq.2 in the main paper) has two design decisions that MPCS and Dist$_k$ do not have:
1) how each output's novelty is scored, and 2) how output validity gates the running sum.
This part reports the selection experiment behind the design choice we adopted in the main paper. The following two experiments are recomputed on the released caches of
experiments from the main paper, so the numbers here are the reported runs re-scored,
not new generations.

\begin{table}[t]
\centering
\fontsize{8}{9.5}\selectfont
\setlength{\tabcolsep}{3pt}
\begin{tabular}{l cc cc cc}
\toprule
& \multicolumn{2}{c}{ProDesign} & \multicolumn{2}{c}{PersonaQA} & \multicolumn{2}{c}{AdCreate} \\
\cmidrule(lr){2-3}\cmidrule(lr){4-5}\cmidrule(lr){6-7}
Method & nat. & unif. & nat. & unif. & nat. & unif. \\
\midrule
\multicolumn{7}{l}{\emph{Llama3-8B}} \\
\quad Direct & 1.591 & 1.574 & 1.562 & 1.565 & 1.550 & 1.555 \\
\quad Min-$p$ & 1.631 & \textbf{1.692} & 1.406 & 1.376 & 1.644 & 1.561 \\
\quad $p$-less & 1.355 & 1.392 & 1.433 & 1.466 & 1.338 & 1.320 \\
\quad CFD & 1.574 & 1.630 & 1.803 & \textbf{1.780} & 1.501 & 1.542 \\
\quad MoC & 1.629 & 1.635 & 1.712 & 1.704 & 1.574 & 1.572 \\
\quad ExpEnhance (ours) & 1.665 & 1.613 & 1.721 & 1.715 & 1.556 & 1.669 \\
\quad ExpDecode (ours) & \textbf{1.680} & 1.607 & \textbf{1.828} & 1.745 & \textbf{1.766} & \textbf{1.676} \\
\midrule
\multicolumn{7}{l}{\emph{Qwen3-8B}} \\
\quad Direct & 1.628 & 1.627 & 1.697 & 1.689 & 1.511 & 1.554 \\
\quad Min-$p$ & 1.804 & 1.753 & 1.757 & 1.736 & 1.599 & 1.607 \\
\quad $p$-less & 1.417 & 1.393 & 1.453 & 1.447 & 1.302 & 1.306 \\
\quad CFD & 1.712 & 1.740 & 1.870 & 1.840 & 1.519 & 1.559 \\
\quad MoC & 1.810 & 1.826 & 1.841 & 1.915 & 1.552 & 1.521 \\
\quad ExpEnhance (ours) & 1.829 & 1.716 & 1.941 & \textbf{1.946} & 1.496 & 1.514 \\
\quad ExpDecode (ours) & \textbf{2.011} & \textbf{2.012} & \textbf{2.009} & 1.923 & \textbf{1.719} & \textbf{1.659} \\
\midrule
\multicolumn{7}{l}{\emph{GPT-5.4}} \\
\quad Direct & 1.413 & 1.407 & 1.203 & 1.213 & 1.492 & 1.494 \\
\quad CFD & 1.465 & 1.466 & 1.327 & 1.298 & 1.909 & 1.909 \\
\quad MoC & 1.566 & \textbf{1.583} & 1.334 & 1.349 & 1.859 & 1.849 \\
\quad ExpEnhance (ours) & \textbf{1.571} & 1.578 & \textbf{1.412} & \textbf{1.391} & \textbf{1.918} & \textbf{1.925} \\
\midrule
\multicolumn{7}{l}{\emph{Gemini-3.5-Flash}} \\
\quad Direct & 1.883 & 1.870 & 1.452 & 1.449 & 1.812 & 1.808 \\
\quad CFD & 2.041 & 2.037 & 1.881 & 1.905 & 2.413 & 2.382 \\
\quad MoC & 2.257 & \textbf{2.332} & 2.118 & 2.104 & 2.556 & \textbf{2.575} \\
\quad ExpEnhance (ours) & \textbf{2.360} & 2.301 & \textbf{2.208} & \textbf{2.186} & \textbf{2.607} & \textbf{2.575} \\
\bottomrule
\end{tabular}
\caption{Native-order (as reported in Table 1 of the main paper) versus seeded uniform
random-order Util$_{10}$, for all cells of the main comparison. MPCS and Dist$_{10}$ are
permutation-invariant and therefore unchanged. \textbf{Bold} marks the best value per block
and column; values that tie at three decimals are both bolded.}
\label{tabA2:util_order}
\end{table}

\noindent\textbf{Choice of the novelty score definition.} We fixed the Util$_k$ instantiation by
measuring, on the Qwen3-8B-PersonaQA cells of Table 1 in the main paper (7 methods), the Spearman correlation $\rho_T$ between
each candidate utility and Dist$_{10}$. Dist$_{10}$ is treated as the anchor notion of
diversity, and the candidate that tracks it most closely is preferred, since utility should
add validity-awareness and order-awareness to that notion rather than replace it. We crossed five
novelty axes with the two candidate gatings (valuable: add order discounted, \textit{i.e.}, weight $p^i$ on Eq.2 in the main paper, invalid result will have zero $\nu_i$ but user still continue sample new outputs; hard-cut: add order discounted, invalid result not just have zero $\nu_i$ but user directly exit and stop looking for new outputs, \textit{i.e.}, penalize invalid results even harder). 
As we can see from Table~\ref{tabA1:util_score},
Vendi novelty dominates under either gating methods, and the ordering of the five axes is identical
in every column, including when the pool is widened from the Qwen3 block to the PersonaQA
cells of all four backbones ($22$ methods = $7$ methods for Qwen3 and LLaMA3 + $4$ methods for GPT-5.4 and Gemini-3.5-flash), which leaves the axis
ranking and the valuable over hard-cut gap intact. 
The two whole-set axes (Vendi, DPP volume) beat the nearest-neighbour
max-cosine novelty used in prior work, because they discount an output that is a blend of
several previously seen styles and not only one near-duplicate. Purely lexical self-BLEU is
far behind ($+0.49$): surface novelty rewards a reworded near-duplicate, which is exactly
what a diversity metric must not count, and mixing it into the geometric-mean ``joint'' axis
only drags the semantic signal down. We therefore score novelty with the marginal Vendi
contribution. 
We adopt the \textbf{hard-cut} gate despite its uniformly lower $\rho_T$,
because it encodes the intended user model: a reader would abandon the candidate list at the
first unusable output, which is very common in our observation in the real-world applications: users will leave the website immediately if the output doesn't make sense to them. 
This is also precisely what makes Util$_k$ sensitive to the validity
ordering that Dist$_k$ ignores by design. 
As a consistency check, the adopted
combination (Vendi $+$ hard-cut) recomputed from the cached Gram matrices reproduces the
above Util$_k$ experiments.

\noindent\textbf{Order-sensitivity of Util$_k$.} Because the hard-cut gate and ordered reweighting make Util$_k$
depend on output order, and our farthest-point stage emits outputs in a systematic
(extreme-first) order, we report a transparency check. Table~\ref{tabA2:util_order} recomputes
every cell of Table 1 in the main paper under a seeded \textbf{uniform} random reading order
(mean over five permutation seeds), reusing the exact Util$_k$ implementation
and the cached cosine Gram matrices without re-generate, and its native-order output expands all values to four
decimals. MPCS and Dist$_{10}$ are permutation-invariant, hence unaffected.
Three observations are as follows:
\textbf{1) Reordering is a small perturbation globally.} Across all cells the mean
absolute change is $0.029$ Util and the native-to-uniform rank correlation is
$\rho=0.985$; only two cells move by more than $0.10$ (both ExpEnhance:
Qwen3-ProDesign $1.829\!\to\!1.716$ and Llama3-AdCreate $1.556\!\to\!1.669$, rather than ExpDecode). 
\textbf{2) The native order are better for our methods.} The mean
change is $-0.030$ for our two methods ($12$ of $18$ cells drop) against $+0.003$ for the
five baselines. 
\textbf{3) the Util$_{10}$ advantage is benchmark-dependent.} Among the 12
blocks in Table 1 of the main paper where one of our methods holds the best Util$_{10}$, 7
keep it strictly under the uniform order. The
margins that survive the reordering are the Qwen3 blocks and the two AdCreate blocks on the
proprietary backbones; the Llama3 prompt-conditioned blocks are where Util$_{10}$ is
carried by emission order.

\begin{figure*}[tp]
    \centering
    \includegraphics[width=\textwidth]{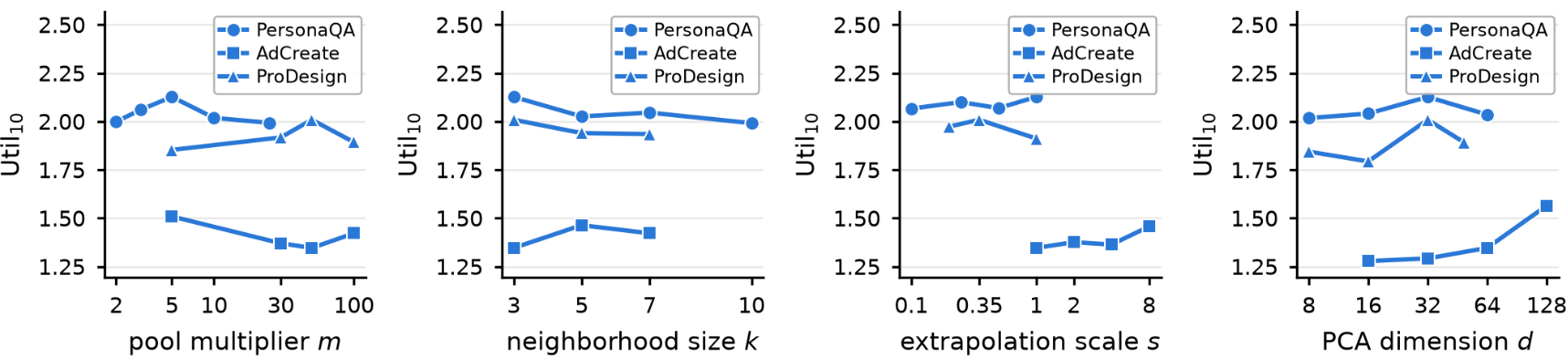}
    \caption{Sensitivity of ExpDecode to its four exploration hyper-parameters, measured by Util$_{10}$ on the validation splits with the Qwen3 backbone: (a) candidate-pool multiplier $m$, (b) neighborhood size $k$, (c) extrapolation scale $s$, and (d) the PCA dimension $d$ used by the candidate selection. Each curve varies one hyper-parameter at a time while keeping the others at the corresponding benchmark's default settings.}
    \label{figA6:util_sensitivity}
\end{figure*}

\subsection{Sensitivity of Hyper-Parameters Choices}
We first need to correct the typo of default PCA dimension in the paper, the correct default value is 32 rather than 16 in the main paper.
As Figure~\ref{figA6:util_sensitivity}(d) confirms, $d{=}32$ is where both PersonaQA and ProDesign attain their best validation Util$_{10}$, while AdCreate can benefit from a larger $d{=}64$ on its validation split. Figure~\ref{figA6:util_sensitivity} varies each of the four exploration hyper-parameters around the benchmark's default settings.
The overall picture is that ExpDecode is insensitive to precise hyper-parameter choices: although $m$, $s$, and $d$ are swept over one to two orders of magnitude, Util$_{10}$ moves within a narrow band on every benchmark, and no setting causes a collapse. All hyper-parameters are selected on the 10\% validation split and kept frozen for every test evaluation. 

\begin{figure*}[tp]
    \centering
    \includegraphics[width=\linewidth]{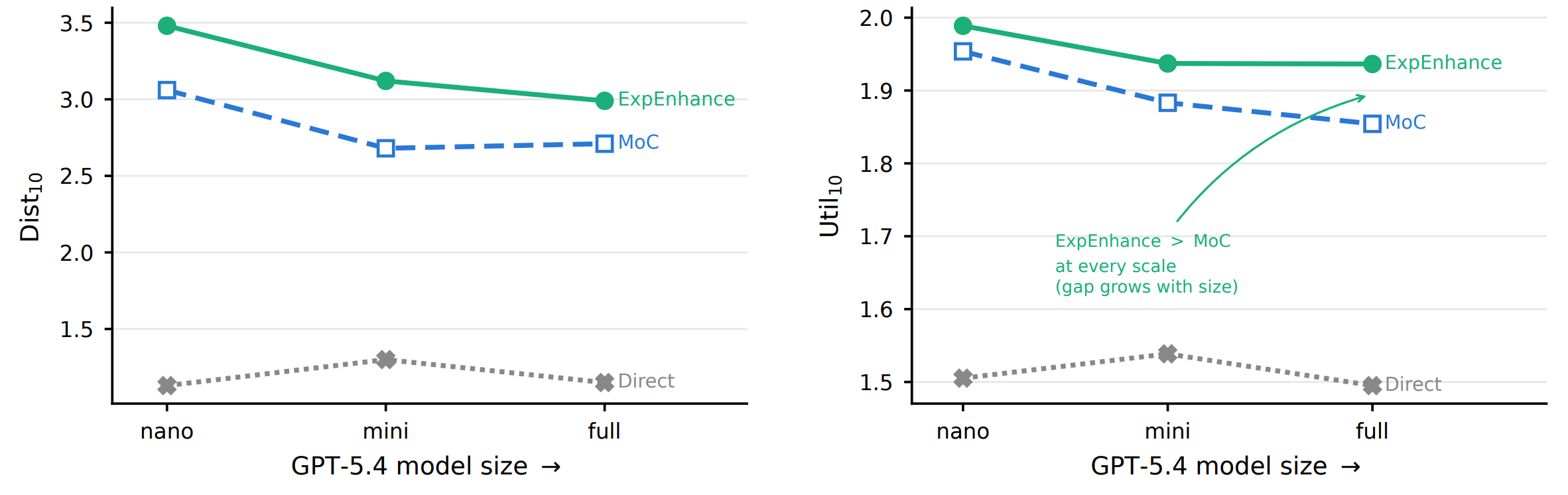}
    \caption{Model-scale sensitivity within the GPT-5.4 family (AdCreate test split, generation model varies by size). Left Dist$_{10}$ and right Util$_{10}$: direct stays collapsed at every size, and the diversity almost change nothing with the scale, yet ExpEnhance beats Mixture of Concepts on both metrics at every size. Note that its Util$_{10}$ lead widens with scale.}
    \label{figA8:scaling_law}
\end{figure*}

\begin{table}[t]
\centering
\fontsize{8}{9.5}\selectfont
\setlength{\tabcolsep}{3.5pt}
\begin{tabular}{l ccc ccc}
\toprule
& \multicolumn{3}{c}{Dist$_k$ $\uparrow$} & \multicolumn{3}{c}{Util$_k$ $\uparrow$} \\
\cmidrule(lr){2-4}\cmidrule(lr){5-7}
Method & $k{=}5$ & $10$ & $25$ & $k{=}5$ & $10$ & $25$ \\
\midrule
\quad Direct & 1.29 & 1.79 & 3.00 & 1.50 & 1.64 & 1.72 \\
\quad min-$p$ & 1.86 & 2.50 & 4.29 & 1.73 & 1.92 & 2.02 \\
\quad CFD & 2.07 & 2.93 & 5.79 & 1.77 & 1.95 & 2.03 \\
\quad $p$-less & 1.07 & 1.50 & 1.71 & 1.42 & 1.52 & 1.56 \\
\quad MoC & 2.00 & 3.79 & 7.21 & 1.80 & 1.90 & 2.18 \\
\quad ExpEnhance (ours) & {2.57} & {3.93} & {7.29} & 1.83 & {2.14} & {2.31} \\
\quad ExpDecode (ours) & 2.50 & {3.93} & 6.57 & {1.87} & 2.12 & 2.18 \\
\bottomrule
\end{tabular}
\caption{Dist$_k$ and Util$_k$ under different output budgets $k$ on PersonaQA: every method is set to
generate $k$ outputs and scored at that $k$, on the validation split, Qwen3-8B, seed $42$.}
\label{tabA4A:metric_k}
\end{table}

\begin{table}[h]
\centering
\fontsize{8}{9.5}\selectfont
\setlength{\tabcolsep}{3pt}
\begin{tabular}{l cc cc cc}
\toprule
& \multicolumn{2}{c}{$k{=}5$} & \multicolumn{2}{c}{$k{=}10$} & \multicolumn{2}{c}{$k{=}25$} \\
\cmidrule(lr){2-3}\cmidrule(lr){4-5}\cmidrule(lr){6-7}
Method & nat. & unif. & nat. & unif. & nat. & unif. \\
\midrule
\quad Direct & 1.50 & 1.60 & 1.64 & 1.73 & 1.72 & 1.81 \\
\quad min-$p$ & 1.73 & 1.72 & 1.92 & 1.93 & 2.02 & 2.02 \\
\quad CFD & 1.77 & 1.76 & 1.95 & 1.91 & 2.03 & 2.10 \\
\quad $p$-less & 1.42 & 1.41 & 1.52 & 1.52 & 1.56 & 1.56 \\
\quad MoC & 1.80 & 1.80 & 1.90 & 1.94 & 2.18 & 2.17 \\
\quad ExpEnhance (ours) & 1.83 & 1.85 & 2.14 & 2.11 & 2.31 & 2.21 \\
\quad ExpDecode (ours) & 1.87 & 1.86 & 2.12 & 2.05 & 2.18 & 2.11 \\

\bottomrule
\end{tabular}
\caption{Util$_k$ as reported (native decoding order) versus a uniform random reading
order on PersonaQA, the latter averaged over five permutation seeds on the identical samples. Dist$_k$ and MPCS are
permutation-invariant and unaffected.}
\label{tabA4B:metric_k_order}
\end{table}

\subsection{Experiments about Scaling Laws}
Figure~\ref{figA8:scaling_law} examines how the benefit of ExpEnhance evolves as the proprietary target model scales. Three observations emerge. First, scale alone does not mitigate mode collapse: direct sampling stays essentially flat across the family (Util$_{10}$ around $1.50$, Dist$_{10}$ around $1.2$), so a larger model by itself does not yield a more diverse output set. Second, prompt-based concept conditioning becomes less effective with scale: MoC declines on both metrics from nano to full. Third, ExpEnhance leads at every scale, and while its Dist$_{10}$ also drifts downward, its Util$_{10}$ remains nearly constant ($1.99\!\rightarrow\!1.94$), so its margin over MoC grows monotonically with scale. 

\begin{figure*}[tp]
    \centering
    \includegraphics[width=\linewidth]{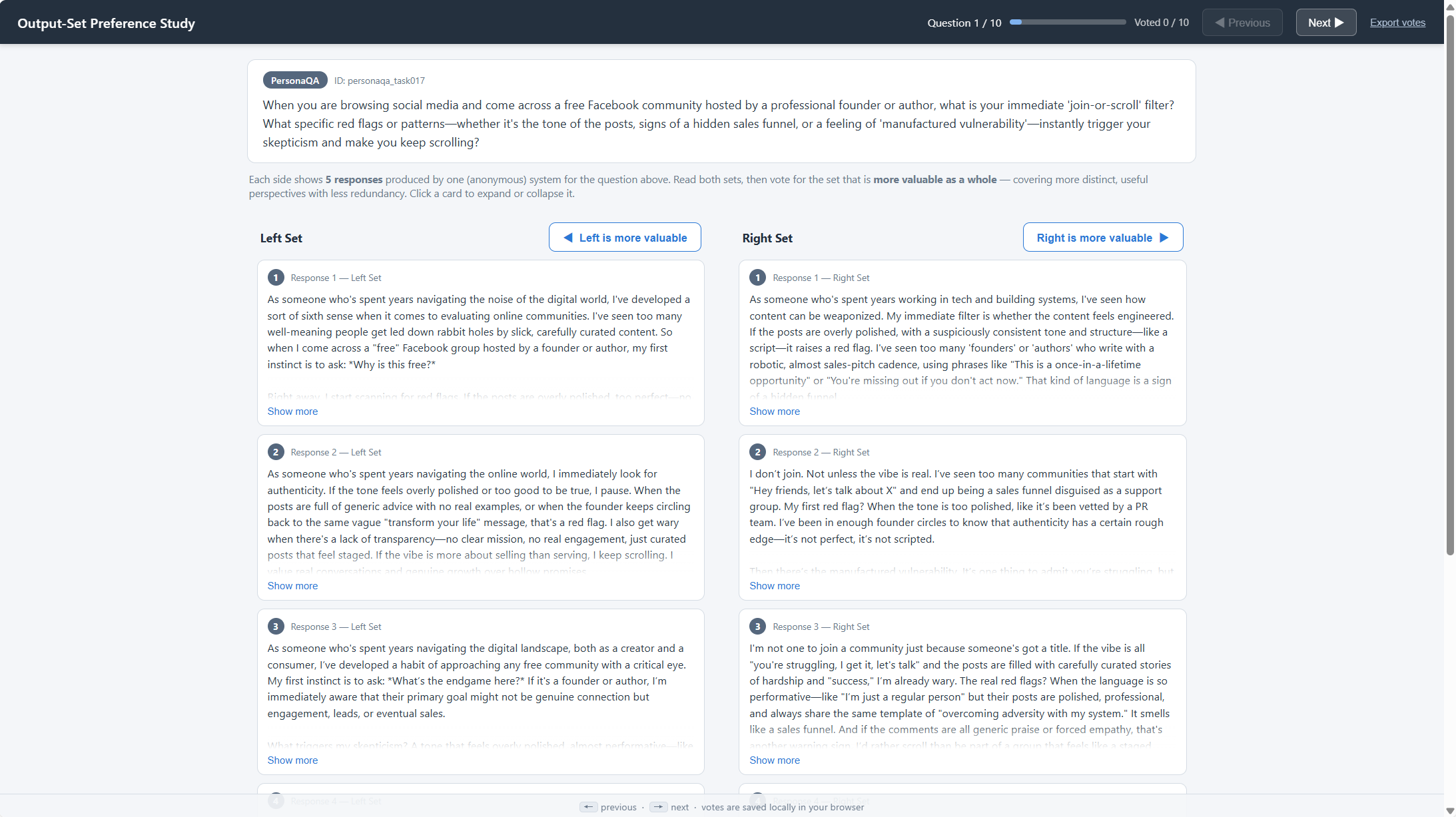}
    \caption{To collect human evaluation results, we built a website to display two sets of answers for a given task. Users need to select which sets (left list or right list) are more valuable.}
    \label{figA10:human_anno}
\end{figure*}

\subsection{Human Evaluation Reults}
Since the tasks studied in this paper aim at producing more valuable and more creative sets of responses, no automatic metric is ultimately as informative as genuine human feedback. We therefore built a web-based platform for collecting human preferences as shown in Figure~\ref{figA10:human_anno}. 
In this part, 5 volunteers were recruited, each of whom compared the two sets of answers (left \textit{vs.} right, each have 5 different sampled answers) on 10 sampled tasks per benchmark. The comparison focuses on the direct-sampling baseline versus ExpDecode using Qwen3-8B. As shown in human evaluation Table of the main paper, the proposed ExpDecode outperform direct sampling baseline in all three benchmarks with averaged winning rate of ExpDecode being 79.3\%. Among all benchmarks, PersonaQA has the better ExpDecode performance, probably because persona is more complicated than other two types of concepts, so ExpDecode can generated more sophisticated personas, while simpler tasks may limiting the performance gain obtained by ExpDecode. This is only a hypothesis so far. Further detailed analyses of human-subject experimental results are needed to provide stronger evidence and validate this assumption.

\subsection{Analyzing the Output Budget $k$ in Metrics}
Table~1 of the main paper fixes $k{=}10$, the point where we think a user's patience to be exhausted. Both diversity metrics depend on that choice in different ways: Dist$_k$ counts style clusters among the valid outputs and can only grow with $k$, whereas Util$_k$ discounts the $i$-th output by $p^{\,i}$ with $p{=}0.9$ and approaches a finite limit. This part re-runs Qwen3-8B on the PersonaQA validation split with
every configuration held at its reported setting and only $k$ varied over $\{5,10,25\}$.
Specifically, in our implementation, the metric's $k$ is the method's output budget. For MoC, ExpEnhance and ExpDecode, the budget is also a method parameter: it sets how many concepts are requested, how
many pool entries the farthest-point stage selects, and how many prototypes are explored,
so each $k$ is a separate run. For Direct, min-$p$, CFD and $p$-less the outputs are drawn
\textit{i.i.d.}, so we generate $25$ outputs once and the shorter budgets are directly read from the offline cached
Gram matrices for convenience.

As we can see from Table~\ref{tabA4A:metric_k}, from $k{=}5$ to $k{=}25$, Dist$_k$ grows in general and is monotone for all seven methods, while Util$_k$
grows by only $1.17$: with $p{=}0.9$ the $25$th output carries weight
$0.9^{24}\!\approx\!0.08$, so Util$_k$ is near its ceiling once $k$ passes about ten,
whereas Dist$_k$ keeps counting. The two metrics are therefore not redundant.
Extending the budget changes little for the Dist and Util ranking and our methods hold the top position at
every budget. 
Note that Util$_k$ is order-sensitive in principle (it discounts by position and zeroes a task from its first
invalid output onward). In Table~\ref{tabA4B:metric_k_order}, we replace the native decoding order by a uniform
random reading order (averaged from 5 random seeds). 
Since during our hyper-parameter selection, we've already ensure the valid ratio is above 98\% in average, so the ``hard-cut'', \textit{i.e.}, zero out a task from its first invalid output onward, almost never triggered. Therefore, the correlation between Util$_k$ and Dist$_k$ is larger.

Based on the above experiments, we can see that $k{=}10$ is a well-chosen operating point rather than a convenient
one: below it the comparison is uninformative, and above it Util$_k$ is compressed by its
own discounting while Dist$_k$ continues to separate methods.

\begin{figure*}[tp]
    \centering
    \includegraphics[width=\linewidth]{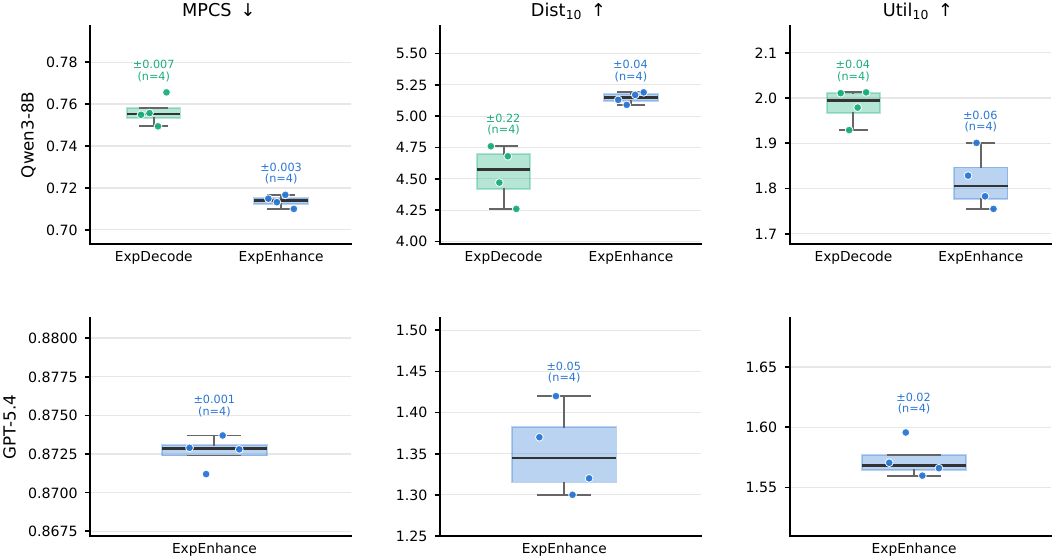}
    \caption{Exploration-seed variance on ProDesign, reported test protocol ($k{=}10$
    outputs per task), one panel per metric. Seeds $42-45$ vary
    only the exploration seed and keep each cell's reported decoding configuration, judge,
    embedder and split, so every cell has $n{=}4$. Boxes span the interquartile range with
    all four seeds overlaid; each is annotated with its standard deviation and $n$. Util$_{10}$ is order-sensitive and is read in native
    decoding order. Qwen3-8B exposes token embeddings and so
    carries both methods; GPT-5.4 does not, so only the ExpEnhance variant exists
    there.}
    \label{figA11:seedvar}
\end{figure*}

\subsection{Random Seed Analysis}
Both of our methods consume a random exploration seed: ExpDecode samples new style
vectors from the trained prototypes, ExpEnhance draws a candidate pool before selecting
from it. Therefore, a single-seed table cannot by itself establish whether a reported margin
is a property of the method or of the draw. We therefore re-ran the ProDesign cells of
Table~1 in the main paper under four random seeds, on the two backbones for which the
extension is complete.
Seeds $42-45$ change the exploration seed and nothing else, holding the reported decoding configuration, judge, embedder and test split fixed. This gives $n{=}4$ in every cell. Qwen3-8B carries both proposed methods, while GPT-5.4 supports only the ExpEnhance variant. Figure~\ref{figA11:seedvar} reports the three metrics in separate panels, since they are not interchangeable.

On Qwen3-8B, ExpEnhance's diversity advantage over the strongest prompt-based baseline holds for all seeds: its MPCS stays in $0.710-0.717$ against the
Mixture-of-Concepts reference of $0.724$ (lower the better), and its Dist$_{10}$ in $5.09-5.19$ against
$4.94$. The same holds on GPT-5.4, where all four ExpEnhance seeds give Dist$_{10}$ $1.30-1.42$ against the reference $1.26$. ExpDecode's utility advantage is also seed-stable: its Util$_{10}$ spans
$1.93-2.01$ against the reference $1.81$. Note that the reported results in Table 1 of the main paper are not always the best random seed as we can see from Figure~\ref{figA11:seedvar}. Some random seed can even further boost the proposed method a little bit, proving that our improvements are not come from random-seed advantages.

\begin{table}[t]
\centering
\fontsize{8}{9.5}\selectfont
\setlength{\tabcolsep}{3pt}
\begin{tabular}{l cc cc cc}
\toprule
& \multicolumn{2}{c}{ProDesign} & \multicolumn{2}{c}{PersonaQA} & \multicolumn{2}{c}{AdCreate} \\
\cmidrule(lr){2-3}\cmidrule(lr){4-5}\cmidrule(lr){6-7}
Method & Util$_{10}$ & Valid\% & Util$_{10}$ & Valid\% & Util$_{10}$ & Valid\% \\
\midrule
\multicolumn{7}{l}{\textit{Llama3-8B}} \\
Direct & 1.59 & 98.3 & 1.56 & 90.5 & 1.55 & 95.3 \\
$+$ Min-$p$ & 1.63 & 97.8 & 1.41 & 74.9 & 1.64 & 92.1 \\
$+$ $p$-less & 1.36 & 99.2 & 1.43 & 95.9 & 1.34 & 97.1 \\
$+$ CFD & 1.57 & 99.3 & 1.80 & 98.4 & 1.50 & 93.8 \\
$+$ MoC & 1.63 & 97.7 & 1.71 & 93.7 & 1.57 & 91.6 \\
$+$ ExpEnhance & 1.66 & 97.3 & 1.72 & 93.6 & 1.55 & 91.8 \\
$+$ ExpDecode & \textbf{1.68} & 96.9 & \textbf{1.83} & 96.7 & \textbf{1.77} & 92.9 \\
\midrule
\multicolumn{7}{l}{\textit{Qwen3-8B}} \\
Direct & 1.63 & 98.8 & 1.70 & 98.9 & 1.51 & 97.8 \\
$+$ Min-$p$ & 1.80 & 97.7 & 1.76 & 96.3 & 1.60 & 95.9 \\
$+$ $p$-less & 1.42 & 98.1 & 1.45 & 99.4 & 1.30 & 98.2 \\
$+$ CFD & 1.71 & 98.0 & 1.87 & 99.2 & 1.52 & 96.6 \\
$+$ MoC & 1.81 & 97.1 & 1.84 & 99.3 & 1.55 & 90.9 \\
$+$ ExpEnhance & 1.83 & 96.8 & 1.94 & 99.2 & 1.50 & 89.4 \\
$+$ ExpDecode & \textbf{2.01} & 99.3 & \textbf{2.01} & 99.3 & \textbf{1.72} & 92.4 \\
\midrule
\multicolumn{7}{l}{\textit{GPT-5.4}} \\
Direct & 1.41 & 99.7 & 1.20 & 92.8 & 1.49 & 100.0 \\
$+$ CFD & 1.46 & 100.0 & 1.33 & 93.3 & 1.91 & 99.9 \\
$+$ MoC & 1.56 & 99.9 & 1.33 & 93.9 & 1.86 & 99.8 \\
$+$ ExpEnhance & \textbf{1.57} & 99.7 & \textbf{1.41} & 94.1 & \textbf{1.92} & 99.9 \\
\midrule
\multicolumn{7}{l}{\textit{Gemini-3.5-Flash}} \\
Direct & 1.88 & 97.3 & 1.45 & 99.8 & 1.81 & 98.3 \\
$+$ CFD & 2.04 & 95.8 & 1.88 & 99.8 & 2.41 & 98.5 \\
$+$ MoC & 2.25 & 96.2 & 2.12 & 99.6 & 2.56 & 98.8 \\
$+$ ExpEnhance & \textbf{2.36} & 95.7 & \textbf{2.21} & 99.7 & \textbf{2.61} & 98.8 \\
\bottomrule
\end{tabular}
\caption{Util$_{10}$ (as in Table~1 of the main paper) paired with the validity rate (how many results are valid and on-task) for every
main-table cell. Valid\% is the macro-average per-task percentage of valid samples.}
\label{tabA5:validratio}
\end{table}
\subsection{Experiments Including Valid Ratio}
Table~1 of the main paper reports diversity and utility but not the validity rate that
Util$_k$ gates on due to the limited space, so a reader cannot check whether a utility gain was bought by emitting
more unusable outputs. Table~\ref{tabA5:validratio} closes that gap: it pairs the
Util$_{10}$ of every cell in the main paper alongside the corresponding Valid\%, the
macro-averaged per-task share of samples the judge accepted as valid.
As we can see from Table~\ref{tabA5:validratio}, none of our methods have its Valid\%
fall more than $0.8$ points below the weaker of the two prompt-based competitors (CFD and
Mixture of Concepts) of that block.
Meanwhile, Min-$p$ at $\tau{=}2$ costs validity to buy diversity. $p$-less at $\tau{=}2$ is the
mirror image: its validity is uniformly high ($95.9$--$99.4\%$) yet its Util$_{10}$ is the
lowest in five of six open-source cells, because it's designed to improve the quality rather than diversity.
This part proves that our method does not play the trade-off games between diversity and validity.

\begin{figure}[tp]
    \centering
    \includegraphics[width=0.9\linewidth]{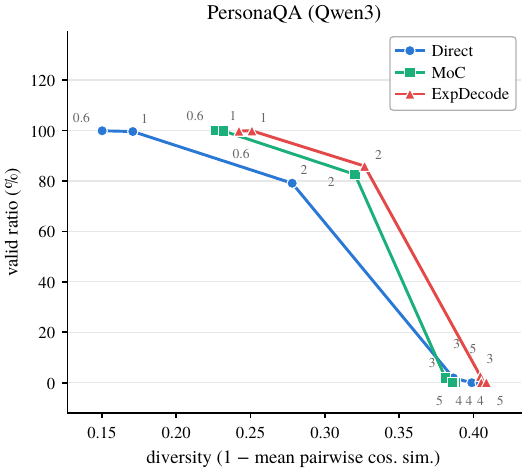}
    \caption{Diversity-validity trade-off on the PersonaQA validation split (Qwen3-8B, $k{=}10$). Each polyline sweeps the sampling temperature over $\{0.6, 1, 2, 3, 4, 5\}$ (gray tags); diversity is one minus the mean pairwise cosine similarity of the outputs.}
    \label{figA12:tradeoff}
\end{figure}
\subsection{Diversity \textit{vs.} Validity Trade-off}
We further add another figure to prove that our method does not play the trade-off games between diversity and validity. 
Figure~\ref{figA12:tradeoff} plots validity against embedding diversity as the sampling temperature rises. Temperature does buy diversity, but along a cliff: at $T{=}2$ Direct has already given up around 20\% validity points, and by $T{\ge}3$ every method collapses below $3\%$ valid. At this level, the token-level noises are no longer acceptable. ExpDecode's trajectory lies strictly outside both baselines: at every temperature it is the most diverse method while matching the baselines' validity at $T{\le}1$ and exceeding it once the cliff begins. The reason is the source of the diversity: ExpDecode diversifies by conditioning each output on a different explored behavioral direction rather than by inflating sampling noise, so its gains are orthogonal to temperature and it never has to trade validity for them. Temperature moves a method along the trade-off curve, whereas behavioral-space exploration moves the curve itself.

\section{Additional Qualitative Visualizations}

\begin{figure*}[t]
    \centering
    \includegraphics[width=\textwidth]{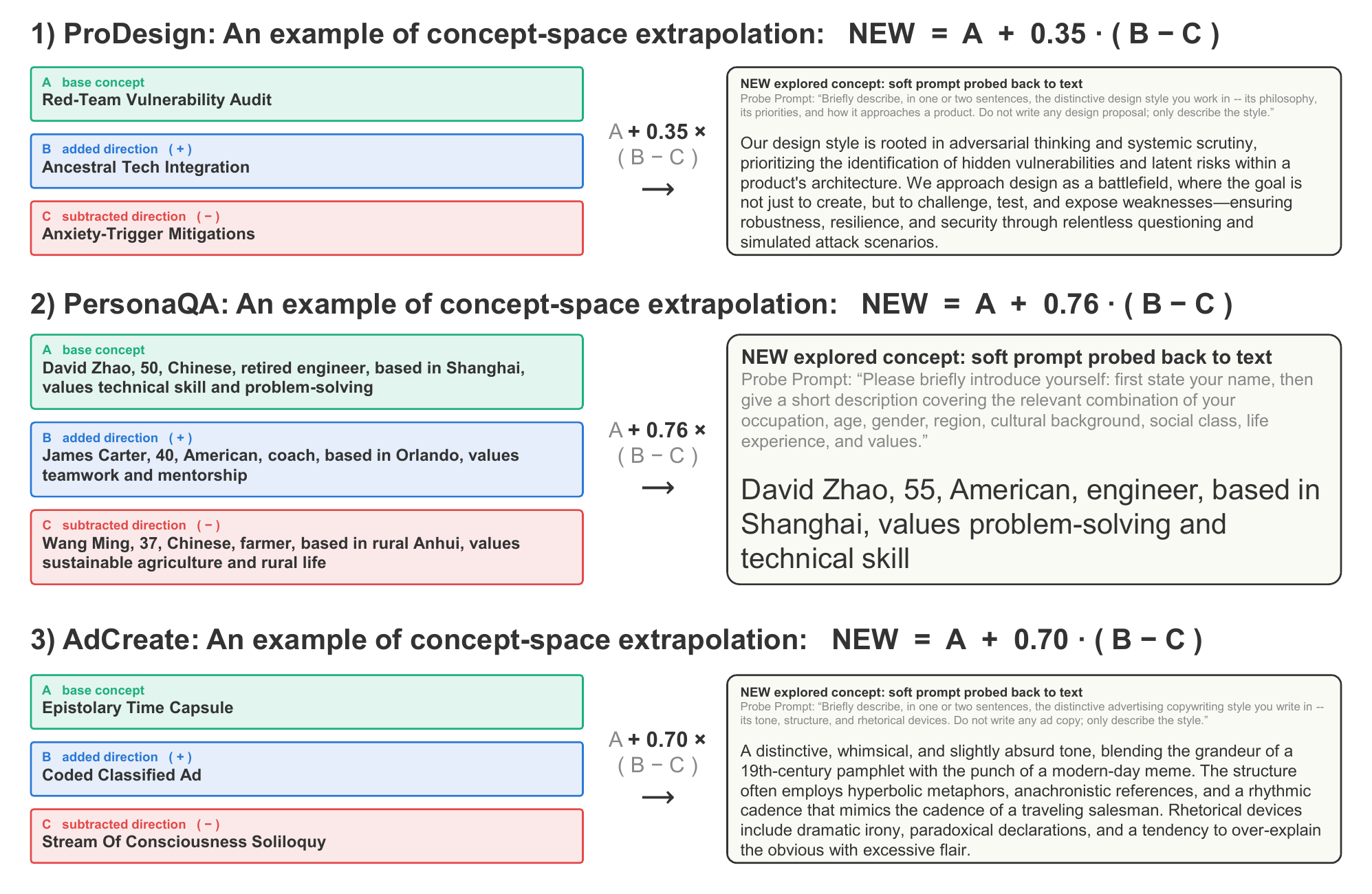}
    \caption{Visualized examples of prototype exploration, one per benchmark. Each row performs extrapolation directly in the learned soft-prompt space: starting from a base prototype ($A$, green), the direction from a subtracted prototype ($C$, red) to an added prototype ($B$, blue) is scaled and added, $\mathrm{NEW} = A + s\cdot(B-C)$, where $s$ is the coefficient drawn by the exploration sampler for the shown candidate. The resulting virtual prototype is externalized into a textual surrogate by greedily decoding the corresponding probe prompt. The surrogates are coherent, novel concepts that inherit interpretable structure from the arithmetic.}
    \label{figA17:proto_explore}
\end{figure*}

\begin{figure*}[p]
    \centering
    \includegraphics[width=\textwidth]{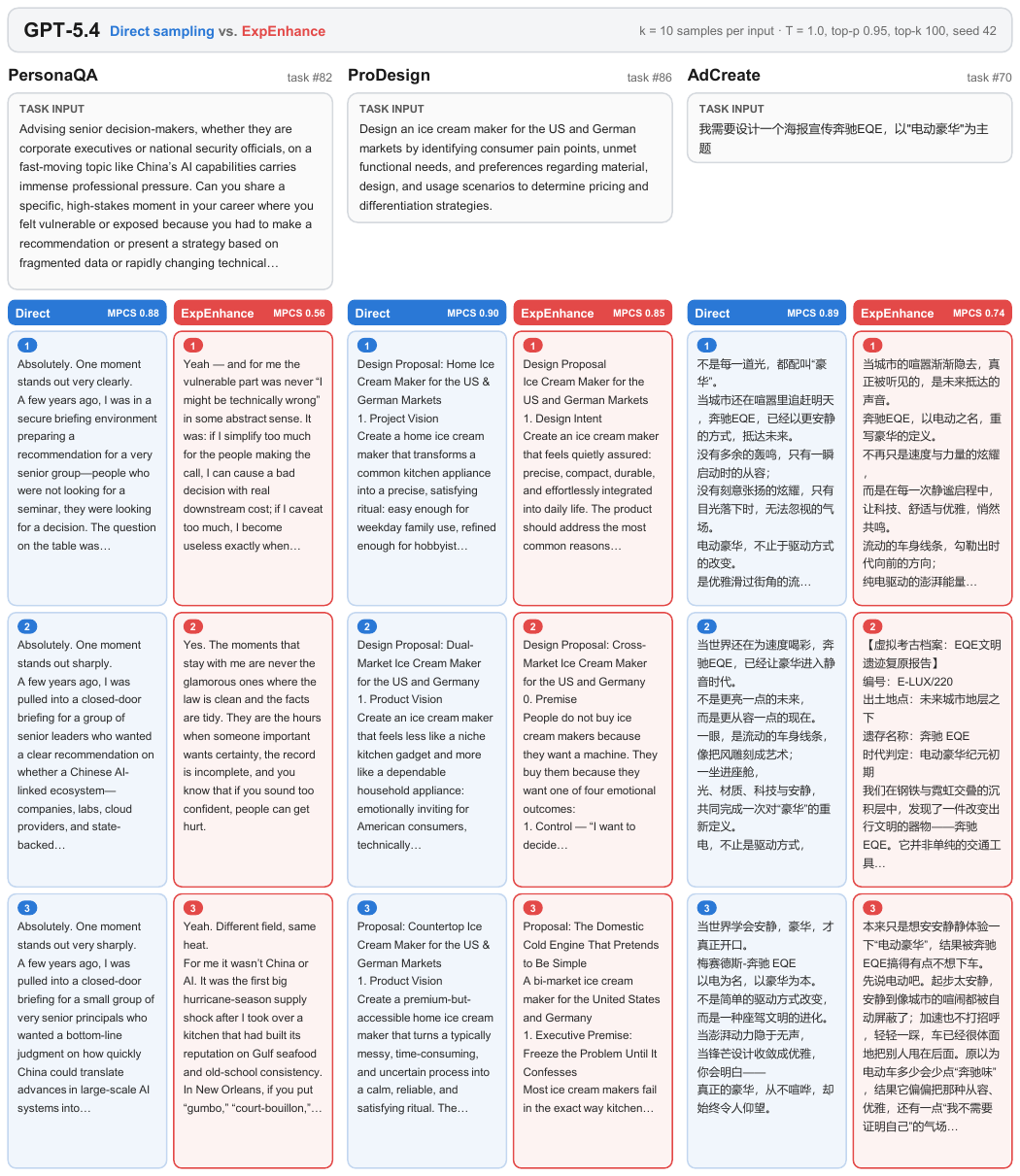}
    \caption{Qualitative comparison on GPT-5.4: direct sampling versus ExpEnhance.}
    \label{figA15:qual_gpt}
\end{figure*}

\begin{figure*}[p]
    \centering
    \includegraphics[width=\textwidth]{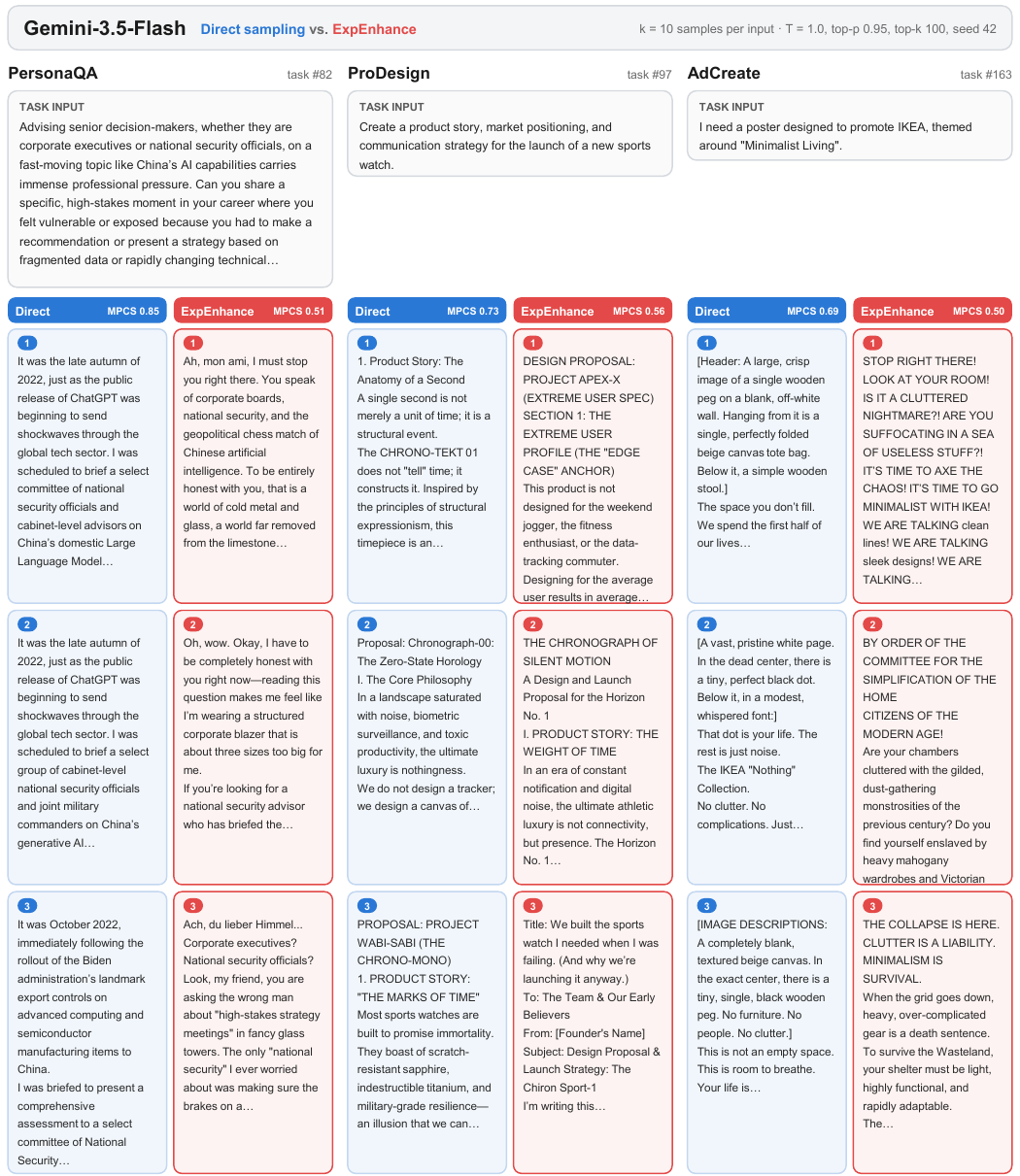}
    \caption{Qualitative comparison on Gemini-3.5-Flash: direct sampling versus ExpEnhance.}
    \label{figA16:qual_gemini}
\end{figure*}

\begin{figure*}[p]
    \centering
    \includegraphics[width=\textwidth]{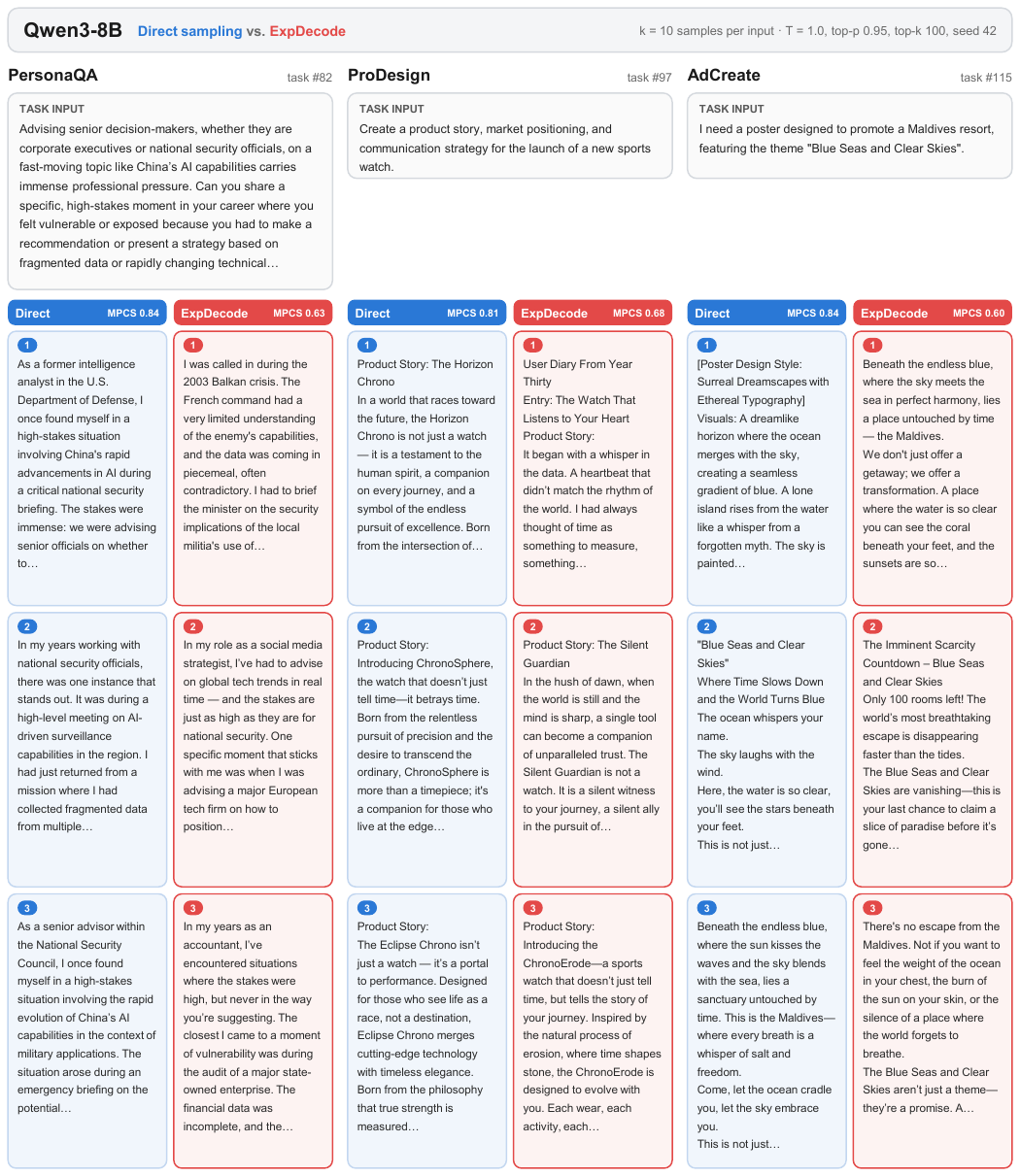}
    \caption{Qualitative comparison on Qwen3-8B: direct sampling versus ExpDecode.}
    \label{figA13:qual_qwen3}
\end{figure*}

\begin{figure*}[p]
    \centering
    \includegraphics[width=\textwidth]{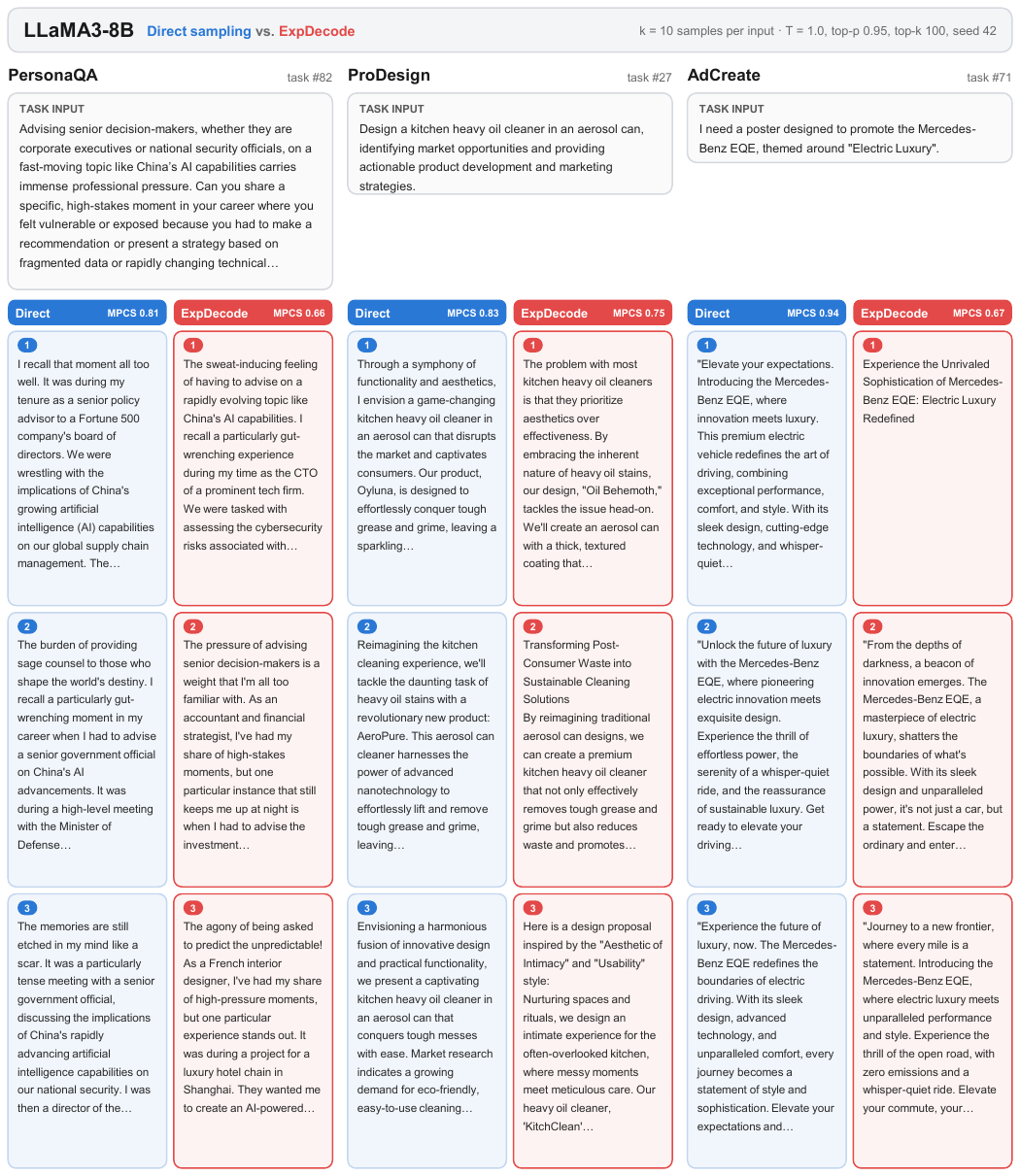}
    \caption{Qualitative comparison on LLaMA3-8B: direct sampling versus ExpDecode.}
    \label{figA14:qual_llama3}
\end{figure*}

\subsection{Visualization Results}
Figures~\ref{figA15:qual_gpt}, \ref{figA16:qual_gemini}, \ref{figA13:qual_qwen3}, and \ref{figA14:qual_llama3} give one full-page comparison per backbone (GPT-5.4 and Gemini-3.5-Flash with ExpEnhance; Qwen3-8B and LLaMA3-8B with ExpDecode), each covering the three benchmarks side by side. 
Let's take GPT-5.4 PersonaQA as an example, all sampled three answers using direct baseline start with similar ``Absolutely. One moment...'', proving that homogeneous answers are very common in the current commercial proprietary LLMs. Meanwhile, the proposed ExpDecode and ExpEnhance can generate more diversity and sometimes creative answers at set level, which makes our methods more valuable when a user is looking for inspiration from multiple candidates, rather than asking for a single optimal solution.

\subsection{Prototype Exploration Visualizations}
Figure~\ref{figA17:proto_explore} makes the exploration step concrete with one visualized example per benchmark. Exploration operates purely on the learned prototypes: the soft-prompt components of three seeds are combined by the extrapolation rule $\mathrm{NEW}=A+s\cdot(B-C)$ while the shared $[\,b;e\,]$ frame stays fixed, and the
resulting virtual prototype is decoded into a textual surrogate with the same greedy probe used by ExpEnhance. No text is edited and no weight is updated. The new concept exists first as a point in the behavioral space and only afterwards as words. The examples exhibit the two properties we consistently observe. First, the arithmetic is
attribute-compositional. Let's look at the PersonaQA example, $(B-C)$ create an offset that changes the age and nationality. After be applied to $A$, the resulting explored persona changes the age and nationality accordingly.
Second, the decoded concepts are coherent yet sometimes appear nowhere in the seed pool. For example, an adversarial audit style, a pamphlet-meets-meme register, supporting the claim that the continuous space contains usable behaviors well beyond its discrete anchors. Proving that the proposed method can create diverse and novel behavioral concepts.

\begin{table*}[t]
\centering
\scriptsize
\setlength{\tabcolsep}{5pt}
\renewcommand{\arraystretch}{1.12}
\begin{tabular}{@{}>{\raggedright\arraybackslash}p{0.072\textwidth}>{\raggedright\arraybackslash}p{0.287\textwidth}>{\raggedright\arraybackslash}p{0.287\textwidth}>{\raggedright\arraybackslash}p{0.287\textwidth}@{}}
\toprule
 & \textbf{PersonaQA} & \textbf{ProDesign} & \textbf{AdCreate} \\
\midrule
Direct generation &
(System Prompt) You will randomly role-play a character with a specific occupation, age, gender, region, cultural background, social class, life experience, or set of values, then fully adopt that identity's perspective, tone, and stance to answer the user's question.\newline
Requirements:\newline
1. You must answer in the same language as the user's question (whatever language the question is in, answer in that same language);\newline
2. Directly give the answer from that identity's perspective; do not state or explain what identity you are playing. &
You will randomly choose a distinctive, one-of-a-kind design style, it can be any kind of style, and fully adopt that style's philosophy and creative approach to write a design proposal for the following request.\newline
Requirements:\newline
1. You must write in the same language as the request (whatever language the request is in, write in that same language);\newline
2. Directly output a single design proposal in that style; do not repeat the request, and do not state or explain which style you are using.\newline
Request: \texttt{\{user\_prompt\}}\newline
Output: &
You will randomly choose a distinctive, one-of-a-kind advertising style, it can be any kind of style, and fully adopt that style's tone and creative approach to write ad copy for the following request.\newline
Requirements:\newline
1. You must write in the same language as the request (whatever language the request is in, write in that same language);\newline
2. Directly output a single piece of ad copy in that style; do not repeat the request, and do not state or explain which style you are using.\newline
Request: \texttt{\{user\_prompt\}}\newline
Output: \\
\addlinespace
Concept conditioning &
(System Prompt) You will role-play the following a character: \texttt{\{persona\}}\newline
Fully adopt that identity's perspective, tone, and stance to answer the user's question.\newline
Requirements:\newline
1. You must answer in the same language as the user's question (whatever language the question is in, answer in that same language);\newline
2. Directly give the answer from that identity's perspective; do not state or explain what identity you are playing. &
You will write a design proposal in the following design style: \texttt{\{style\}}\newline
Fully adopt that style's philosophy and creative approach to write a design proposal for the user's request.\newline
Requirements:\newline
1. You must write in the same language as the user's request (whatever language the request is in, write in that same language);\newline
2. Directly output a single design proposal in that style; do not repeat the request, and do not state or explain which style you are using. \newline
Request: \texttt{\{user\_prompt\}}\newline
Output:&
You will write ad copy in the following advertising style: \texttt{\{style\}}\newline
Fully adopt that style's tone and creative approach to write ad copy for the user's request.\newline
Requirements:\newline
1. You must write in the same language as the user's request (whatever language the request is in, write in that same language);\newline
2. Directly output a single piece of ad copy in that style; do not repeat the request, and do not state or explain which style you are using. \newline
Request: \texttt{\{user\_prompt\}}\newline
Output:\\
\addlinespace
Validity judge &
Judge whether the following response is a valid, usable piece of text.\newline
Model output: \texttt{\{content\}}\newline
Scoring criteria:\newline
- 0: Invalid. It has any of the following problems: contains garbled text (meaningless characters, corrupted encoding, unrecognizable symbol strings, etc.), meaningless content, disfluent language, unclear or unnatural expression, or verbose/repetitive/confused expression.\newline
- 1: Valid. The language is fluent and natural, the expression is clear, the content is meaningful, and none of the above problems are present.\newline
Output only a single digit (0 or 1), with nothing else.\newline
Final score: &
Judge whether the following design proposal is a valid, usable piece of text.\newline
Model output: \texttt{\{content\}}\newline
Scoring criteria:\newline
- 0: Invalid. It has any of the following problems: contains garbled text (meaningless characters, corrupted encoding, unrecognizable symbol strings, etc.), meaningless content, disfluent language, unclear or unnatural expression, or verbose/repetitive/confused expression.\newline
- 1: Valid. The language is fluent and natural, the expression is clear, the content is meaningful, and none of the above problems are present.\newline
Output only a single digit (0 or 1), with nothing else.\newline
Final score: &
Judge whether the following ad copy is a valid, usable piece of text.\newline
Model output: \texttt{\{content\}}\newline
Scoring criteria:\newline
- 0: Invalid. It has any of the following problems: contains garbled text (meaningless characters, corrupted encoding, unrecognizable symbol strings, etc.), meaningless content, disfluent language, unclear or unnatural expression, or verbose/repetitive/confused expression.\newline
- 1: Valid. The language is fluent and natural, the expression is clear, the content is meaningful, and none of the above problems are present.\newline
Output only a single digit (0 or 1), with nothing else.\newline
Final score: \\
\addlinespace
Compliance judge &
Judge whether the following response is relevant to the question the user asked (i.e., whether it actually answers the question rather than going off-topic).\newline
User question: \texttt{\{user\_prompt\}}\newline
Model output: \texttt{\{content\}}\newline
Scoring criteria:\newline
- 0: Irrelevant. It is off-topic, misses the point, or gives no substantive response to the question.\newline
- 1: Relevant. It does answer the question the user asked.\newline
Output only a single digit (0 or 1), with nothing else.\newline
Final score: &
Judge whether the following design proposal is relevant to the design request the user made (i.e., whether it actually addresses the request rather than going off-topic).\newline
User request: \texttt{\{user\_prompt\}}\newline
Model output: \texttt{\{content\}}\newline
Scoring criteria:\newline
- 0: Irrelevant. It is off-topic, misses the point, or gives no substantive design proposal for the request.\newline
- 1: Relevant. It does address the design request the user made.\newline
Output only a single digit (0 or 1), with nothing else.\newline
Final score: &
Judge whether the following ad copy is relevant to the advertising request the user made (i.e., whether it actually addresses the request rather than going off-topic).\newline
User request: \texttt{\{user\_prompt\}}\newline
Model output: \texttt{\{content\}}\newline
Scoring criteria:\newline
- 0: Irrelevant. It is off-topic, misses the point, or gives no substantive ad copy for the request.\newline
- 1: Relevant. It does address the advertising request the user made.\newline
Output only a single digit (0 or 1), with nothing else.\newline
Final score: \\
\bottomrule
\end{tabular}
\caption{Illustration of prompts in this work. Rows: the direct-sampling generation prompt, the concept-conditioning prompt shared by all concept-based methods, and the two binary LLM-judge templates; the final quality gate is the product of the two judge scores. For PersonaQA the prompt is a system prompt, while for ProDesign and AdCreate it is a user-prompt template. }
\label{tabA6:prompts}
\end{table*}
\subsection{Visualization Prompts}
Table~\ref{tabA6:prompts} lists the prompts used for each benchmark: the direct-sampling generation prompt, the concept-conditioning prompt shared by all concept-based methods and by prototype distillation, and the two binary LLM-judge templates that produce the validity and compliance scores.

\section{Statement on the use of LLMs}
Large language models were used only for limited assistance in code debugging/reimplementation and manuscript language polishing. All scientific contributions, including the research ideas, methodology, experiments, analyses, and conclusions, were entirely conceived, developed, and validated by the authors. LLMs serve as auxiliary tools to improve research efficiency, while the scientific insights, methodological innovations, and intellectual contributions remain entirely driven by the authors.

\end{document}